\PassOptionsToPackage{table}{xcolor}
\documentclass{article} 
\usepackage{iclr2027_conference,times}

\usepackage{amsmath,amsfonts,bm}

\def\eqref#1{equation~\ref{#1}}

\def\1{\bm{1}}

\DeclareMathAlphabet{\mathsfit}{\encodingdefault}{\sfdefault}{m}{sl}
\SetMathAlphabet{\mathsfit}{bold}{\encodingdefault}{\sfdefault}{bx}{n}

\usepackage{microtype}
\usepackage{hyperref}
\usepackage{url}
\usepackage{booktabs}
\usepackage{tabularx}
\usepackage{array}
\usepackage{multirow}
\usepackage{threeparttable}
\usepackage{makecell}
\usepackage{xcolor}
\usepackage[most]{tcolorbox}
\tcbuselibrary{listings,breakable,skins}
\usepackage{enumitem}
\usepackage{subcaption}

\usepackage{pifont}
\usepackage{graphicx}
\usepackage{amssymb}
\usepackage{fontawesome5}
\usepackage{wrapfig}

\definecolor{TableHeader}{RGB}{242,244,247}
\definecolor{LocalBlue}{RGB}{52,120,246}
\definecolor{APIGreen}{RGB}{38,166,91}
\definecolor{LightBlue}{RGB}{232,240,254}
\definecolor{LightGreen}{RGB}{232,245,233}
\definecolor{BestColor}{RGB}{255,248,225}
\definecolor{SecondColor}{RGB}{240,244,255}

\definecolor{modellink}{RGB}{0,0,0}

\definecolor{linkblue}{HTML}{6F8FAF}
\hypersetup{
    colorlinks=true,
    citecolor=blue,
}

\newcommand{\modellink}[3]{%
  \raisebox{-0.15em}{\includegraphics[height=1.15em]{#1}}%
  \hspace{0.35em}%
  \href{#3}{\textcolor{modellink}{#2}}%
}

\newtcblisting{promptbox}[1]{
    enhanced,
    breakable,
    listing only,
    title={#1},
    fonttitle=\bfseries\small,
    colback=gray!3,
    colframe=black!35,
    boxrule=0.4pt,
    arc=1mm,
    left=1.5mm,
    right=1.5mm,
    top=1mm,
    bottom=1mm,
    before skip=6pt,
    after skip=6pt,
    listing options={
        basicstyle=\ttfamily\scriptsize,
        breaklines=true,
        columns=fullflexible,
        keepspaces=true,
        showstringspaces=false
    }
}

\colorlet{revisionblue}{black}
\newcommand{\rev}[1]{#1}

\definecolor{mtsblue}{RGB}{33,91,166}
\newcommand{\linkicon}[1]{%
  \raisebox{-0.18em}{\includegraphics[height=1.05em]{figures/icons/#1.pdf}}}
\title{Mind the Space: Benchmarking Spatial State Evolution in Video World Models\\[0.35em]
{\normalfont\large\hypersetup{urlcolor=mtsblue}%
\hspace*{\tabcolsep}%
\href{https://mts-bench.github.io/}{\linkicon{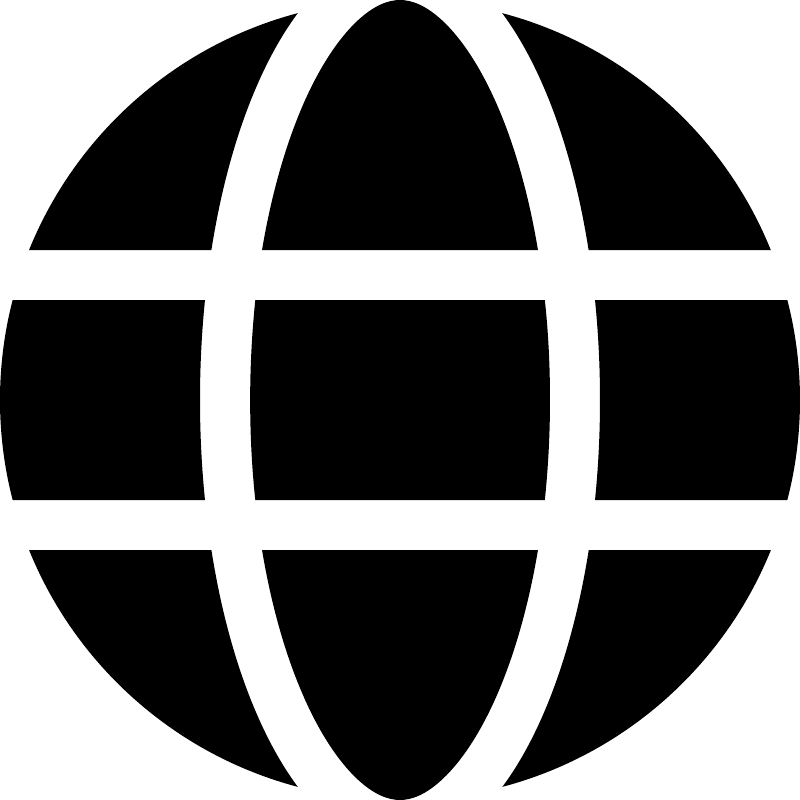}\,Project Page}\hspace{2.5em}%
\href{https://github.com/XinyunLiu123/MTS-Bench}{\linkicon{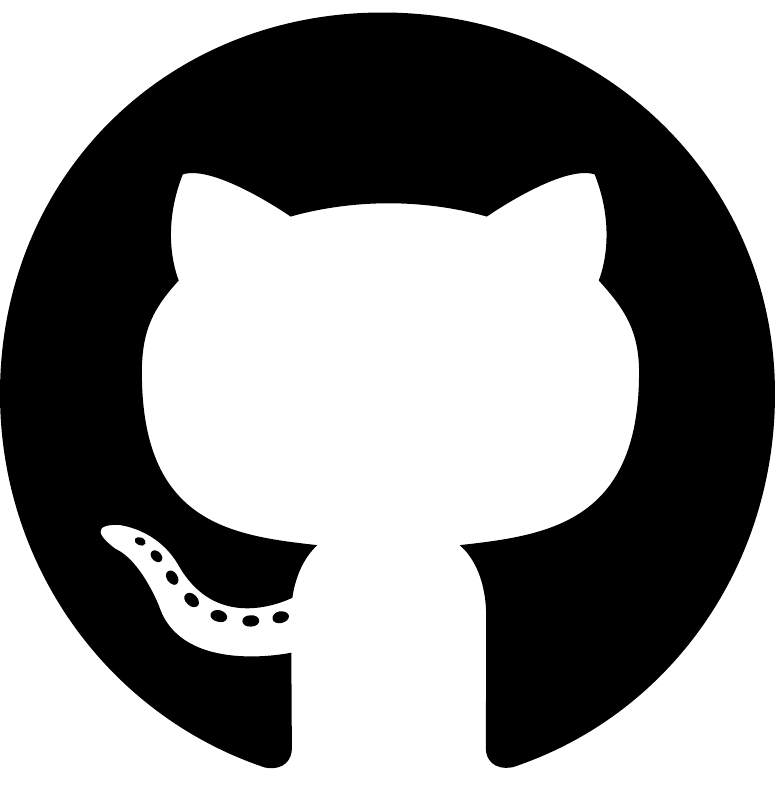}\,GitHub}\hspace{2.5em}%
\href{https://huggingface.co/datasets/Xinyun-Liu/MTS-Bench}{\linkicon{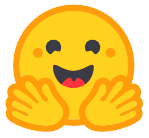}\,Hugging Face}}}

\author{%
  \textbf{Xinyun Liu}$^{1}$,\hspace{0.22em}%
  \textbf{Mingyang Wu}$^{1}$,\hspace{0.22em}%
  \textbf{Yi Nian}$^{2}$,\hspace{0.22em}%
  \textbf{Siyuan Yang}$^{1}$,\hspace{0.22em}%
  \textbf{Fangzhou Lin}$^{1,3,4}$,\hspace{0.22em}%
  \textbf{Zhengzhong Tu}$^{1}$\thanks{Corresponding author: \href{mailto:tzz@tamu.edu}{\texttt{tzz@tamu.edu}}}\\[8pt]
  \normalfont $^{1}$Texas A\&M University,
  \normalfont $^{2}$University of Southern California \\
  \normalfont $^{3}$Worcester Polytechnic Institute,
  \normalfont $^{4}$Tohoku University%
}

\iclrfinalcopy
\begin{document}
\maketitle
\lhead{Accepted as a conference paper at ICLR 2027}

\newcommand{\mtsPreprint}{}
\vspace{-1.2em}
\begin{abstract}
A generated video can depict the requested action while failing to realize its spatial consequences. 
We introduce \textbf{MTS-Bench} (Mind the Space Benchmark), which evaluates this distinction through interventions whose task-supported spatial consequences are not fully narrated in the prompt. 
Its 337 curated cases pair image-to-video (I2V) and text-to-video (T2V) formulations across scene, view, and coupled motion. 
Case-specific rubrics assess initial-state fidelity, instruction execution, consequence prediction, temporal consistency, and endpoint completion. 
We evaluate nine I2V and eight T2V generators on a fixed 150-case subset, using a VLM scorer audited against blinded human ratings and selectively calibrated by dimension. 
The highest-scoring generator obtains 80.2 on instruction following and 56.2 on consequence prediction in I2V; the corresponding T2V scores are 77.2 and 62.4 (out of 100). 
Matched qualitative examples expose action without the required spatial change, while dimension profiles distinguish generators with similar aggregate scores. 
Evaluator analysis further shows that strong agreement with aggregate rankings can coexist with weak discrimination between videos. 
MTS-Bench makes intervention-induced spatial evolution an explicit, diagnosable evaluation target for video world models. 
\ifdefined\mtsPreprint
We release all the code and results at \url{https://mts-bench.github.io/}.
\fi
\end{abstract}

\section{Introduction}
\label{sec:introduction}

Video generators increasingly serve as candidates for world models, with applications in action-conditioned simulation and embodied learning \citep{brooks2024video,bruce2024genie,parker2024genie,agarwal2025cosmos}. Their usefulness in these settings depends on whether an action produces the corresponding change in the scene. Advances in visual realism \citep{kong2024hunyuanvideo,polyak2024movie} make this requirement easy to overlook: a video may depict the right action while leaving the relevant spatial relations wrong. Consider an ego vehicle following a lead vehicle at the same speed. If the ego vehicle accelerates while the lead vehicle maintains its speed, the gap should shrink; visible forward motion alone does not establish that this relation has changed. This raises a concrete question for video world models: \emph{can they realize the spatial consequences of an intervention when those consequences are not explicitly described?}

Existing benchmarks evaluate perceptual quality, instruction adherence, physical plausibility, and interaction \citep{huang2024vbench,li2026worldmodelbench,han-etal-2026-oscbench,ying2026wbenchcomprehensivemultiturnbenchmark}. Spatial evaluation further tests controllability under prescribed camera trajectories in WorldScore \citep{duan2025worldscore} and changes between text-specified relations in SpatialAlign \citep{liu2026spatialalignaligningdynamicspatial}. We focus on the relation between the instructed action and its \emph{unstated but context-supported spatial consequences}. This distinction matters because prompt satisfaction can reward the visible action without establishing its outcome, while a single reference continuation cannot represent every valid realization. Testing the consequence requires a criterion derived from the initial state and intervention, together with separate judgments of action execution and spatial consistency. MTS-Bench makes this distinction explicit across object motion, viewpoint changes, and their interaction (Table~\ref{tab:benchmark_comparison}).

\begin{figure}[t]
    \centering
    \includegraphics[width=\textwidth]{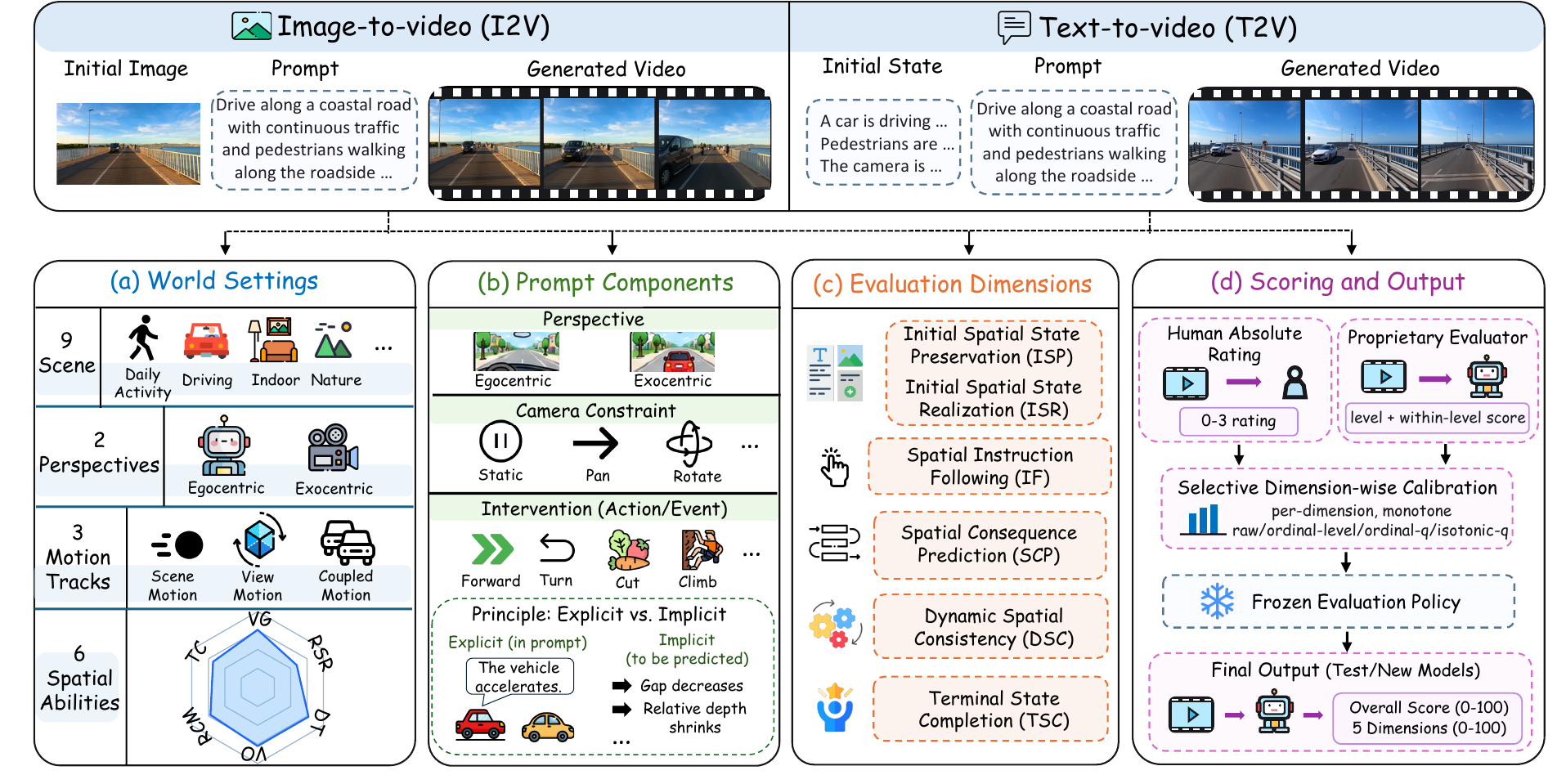}
    \caption{
    \textbf{Overview of MTS-Bench.}
    Three motion-source tracks and six spatial abilities organize dynamic spatial evaluation across diverse scenes and perspectives.
    I2V and T2V inputs specify an initial state and intervention, which may include an explicit task goal, without narrating the full spatial evolution.
    Five rubric-based dimensions assess generated videos; a frozen evaluator is checked against human ratings for scalable scoring.
    }
    \label{fig:spavobench_overview}
    \vspace{-4mm}
\end{figure}

We introduce \textbf{MTS-Bench} (Mind the Space Benchmark), a collection of 337 paired image-to-video (I2V) and text-to-video (T2V) tasks. Each task specifies an initial state and intervention, including an explicit goal where needed, while leaving the full spatial evolution to the generator. I2V supplies the initial image; T2V describes the corresponding task-relevant state. Case-specific rubrics identify the consequences supported by that context without requiring reproduction of a source video. The cases span egocentric and exocentric perspectives, three motion-source tracks---Scene Motion, View Motion, and Coupled Motion---and six spatial abilities (Figure~\ref{fig:spavobench_overview}). A fixed 150-case subset supports the model comparison.

Five evaluation dimensions distinguish initial-state fidelity, instruction execution, consequence prediction, temporal consistency, and endpoint completion. This decomposition identifies whether a model establishes the scene, performs the action, realizes its consequences, and maintains the resulting geometry. Across nine I2V and eight T2V generators, the highest-scoring generator obtains 80.2 on instruction following but 56.2 on consequence prediction in I2V; matched examples show actions with incomplete spatial outcomes. We also examine the reliability of the measurement: a frozen VLM scorer is assessed against blinded human ratings at the video and generator levels, with selective calibration where supported by an audit. Together, these analyses expose both generator failure profiles and the limits of automatic evaluation.
Our contributions are threefold:
\begin{itemize}[nosep, leftmargin=*]
    \item \textbf{A test of intervention-induced spatial change.} We separate what a prompt instructs from the spatial consequences implied by its context, with distinct criteria for execution, consequence, consistency, and completion.
    \item \textbf{A benchmark with structured diagnostic coverage.} MTS-Bench pairs 337 I2V/T2V tasks with case-specific rubrics across scene, view, and coupled motion, six spatial abilities, and two viewing perspectives.
    \item \textbf{An empirical account of spatial failure and evaluator reliability.} A 150-case study reveals instruction--consequence score gaps and different failure profiles behind similar totals; human comparisons distinguish score agreement, video discrimination, and generator ranking.
\end{itemize}

\section{Related Work}
\label{sec:related_work}

\definecolor{benchNavy}{HTML}{1D1D1F}
\definecolor{benchBlue}{HTML}{F0F0F3}
\definecolor{benchStripe}{HTML}{F7F7F9}
\definecolor{benchTeal}{HTML}{0071E3}
\definecolor{benchPresent}{HTML}{EAF3FF}
\definecolor{benchHighlight}{HTML}{EAF3FF}
\definecolor{benchMuted}{HTML}{8E8E93}
\definecolor{benchMotion}{HTML}{F0F0F3}
\definecolor{benchEval}{HTML}{F0F0F3}
\definecolor{benchProtocol}{HTML}{F0F0F3}
\definecolor{benchRule}{HTML}{D2D2D7}
\newcommand{\covyes}{\textcolor{benchTeal}{\ensuremath{\bullet}}}
\newcommand{\covno}{\textcolor{benchMuted}{\ensuremath{\circ}}}

\begin{table*}[t]
    \centering
    \caption{\textbf{Coverage of dynamic spatial benchmarks.} Filled circles indicate a dedicated task, subset, or metric with reported results. Open circles indicate no dedicated evaluation; related examples may still occur in the data.}
    \vspace{-2mm}
    \label{tab:benchmark_comparison}

    \begingroup
    \fontsize{9}{10.5}\selectfont
\color{benchNavy}
    \setlength{\tabcolsep}{2.2pt}
    \renewcommand{\arraystretch}{1.12}
    \arrayrulecolor{benchRule}

    \begin{tabular*}{\textwidth}{@{\extracolsep{\fill}}lrc ccc ccccc cc@{}}
        \toprule
        \rowcolor{benchBlue}
        \textcolor{benchNavy}{\textbf{Benchmark}}
        & \multicolumn{2}{c}{\textcolor{benchNavy}{\textbf{Data}}}
        & \multicolumn{3}{>{\columncolor{benchMotion}}c}{\textcolor{benchNavy}{\textbf{Motion coverage}}}
        & \multicolumn{5}{>{\columncolor{benchEval}}c}{\textcolor{benchNavy}{\textbf{Evaluation}}}
        & \multicolumn{2}{>{\columncolor{benchProtocol}}c}{\textcolor{benchNavy}{\textbf{Protocol}}} \\
        \rowcolor{benchBlue}
        & \textbf{Scale}
        & \textbf{Persp.}
        & \textbf{Scene}
        & \textbf{View}
        & \textbf{Cpl.}
        & \textbf{Ground.}
        & \textbf{Exec.}
        & \textbf{Pred.}
        & \textbf{Maint.}
        & \textbf{Diag.}
        & \textbf{Ref.}
        & \textbf{H+V} \\
        \midrule

        \rowcolor{benchStripe}
        WorldModelBench
        & 350
        & Ego/Exo
        & \covno & \covno & \covno & \covno & \covyes
        & \covno & \covno & \covno & \covno & \covyes \\

        PAI-Bench
        & 2{,}808
        & Ego/Exo
        & \covno & \covno & \covno & \covno & \covno
        & \covno & \covno & \covno & \covno & \covno \\

        \rowcolor{benchStripe}
        Physics-IQ
        & 198
        & Exo
        & \covyes & \covno & \covno & \covno & \covno
        & \covyes & \covno & \covno & \covyes & \covno \\

        Physion-Eval
        & 2{,}486
        & Ego/Exo
        & \covyes & \covno & \covno & \covno & \covno
        & \covno & \covno & \covyes & \covyes & \covno \\

        \rowcolor{benchStripe}
        WorldScore
        & 3{,}000
        & Exo
        & \covyes & \covyes & \covno & \covno & \covyes
        & \covno & \covyes & \covno & \covno & \covno \\

        SpatialAlign
        & 120
        & Exo
        & \covyes & \covno & \covno & \covyes & \covyes
        & \covno & \covno & \covno & \covno & \covno \\

        \rowcolor{benchStripe}
        WBench
        & 289
        & Ego/Exo
        & \covyes & \covyes & \covno & \covno & \covyes
        & \covno & \covyes & \covno & \covno & \covyes \\
        \midrule

        \rowcolor{benchHighlight}
        \textcolor{benchNavy}{\textbf{MTS-Bench (Ours)}}
        & \textcolor{benchNavy}{\textbf{337}}
        & \textcolor{benchNavy}{\textbf{Ego/Exo}}
        & \covyes & \covyes & \covyes & \covyes & \covyes
        & \covyes & \covyes & \covyes & \covyes & \covyes \\

        \bottomrule
    \end{tabular*}

    \vspace{3pt}
    \begin{minipage}{\textwidth}
    \footnotesize\color{black!68}
    \textbf{Key:} \covyes\ dedicated evaluation; \covno\ none dedicated. Cpl. = coupled motion; Ground. = spatial grounding; Exec. = instructed execution; Pred. = consequence prediction; Maint. = world-state maintenance; Diag. = error diagnosis; Ref. = paired source continuation; H+V = joint human--VLM evaluation.
    \end{minipage}

    \endgroup
    \vspace{-3mm}
\end{table*}

\paragraph{Video generation and world-model evaluation.}
Generators such as CogVideoX, HunyuanVideo, Wan and Movie Gen have advanced fidelity and controllability \citep{yang2025cogvideox,kong2024hunyuanvideo,wan2025wan,polyak2024movie}, motivating their use for action-conditioned simulation \citep{yue2025simulating,shang2026roboscape,gao2024vista}. VBench, VBench++, EvalCrafter, and T2V-CompBench evaluate visual quality, temporal coherence, and compositional prompt satisfaction \citep{huang2024vbench,huang2025vbench++,10657882,sun2025t2v}. WorldModelBench, PAI-Bench, Physics-IQ, and Physion-Eval examine instruction adherence, physical prediction, and physical failures \citep{li2026worldmodelbench,zhou2026pai,motamed2026generative,zhang2026physionevalevaluatingphysicalrealism}. OSCBench targets object state changes, while interaction benchmarks assess navigation and multi-turn consistency \citep{han-etal-2026-oscbench,wu2026omniworldbenchcomprehensiveinteractioncentricevaluation,ying2026wbenchcomprehensivemultiturnbenchmark}. These settings establish the relevance of evaluating changes in world state.

\paragraph{Spatial evaluation and the position of MTS-Bench.}
WorldScore measures controllability, quality, and dynamics under next-scene and camera-trajectory specifications \citep{duan2025worldscore}. SpatialAlign's DSR-Score uses tracked object geometry to evaluate relations stated in text; its controlled tasks specify an animal's initial and final relation to a static object \citep{liu2026spatialalignaligningdynamicspatial}. MTS-Bench asks whether a specified intervention realizes additional, context-supported spatial consequences. Its case-specific criteria cover relative depth, occlusion, topology, and joint camera--object motion, alongside explicit instruction execution. The contribution lies in this task-and-rubric design and the resulting failure diagnosis. The standard calibration methods support measurement, with evaluator limitations assessed empirically in Sec.~\ref{sec:vlm_human_alignment}.

\section{The MTS-Bench Dataset}
\label{sec:dataset}

\subsection{Data Sources and Sample Curation}
\label{sec:data_curation}

\begin{figure*}[t]
    \centering
    \includegraphics[width=\textwidth]{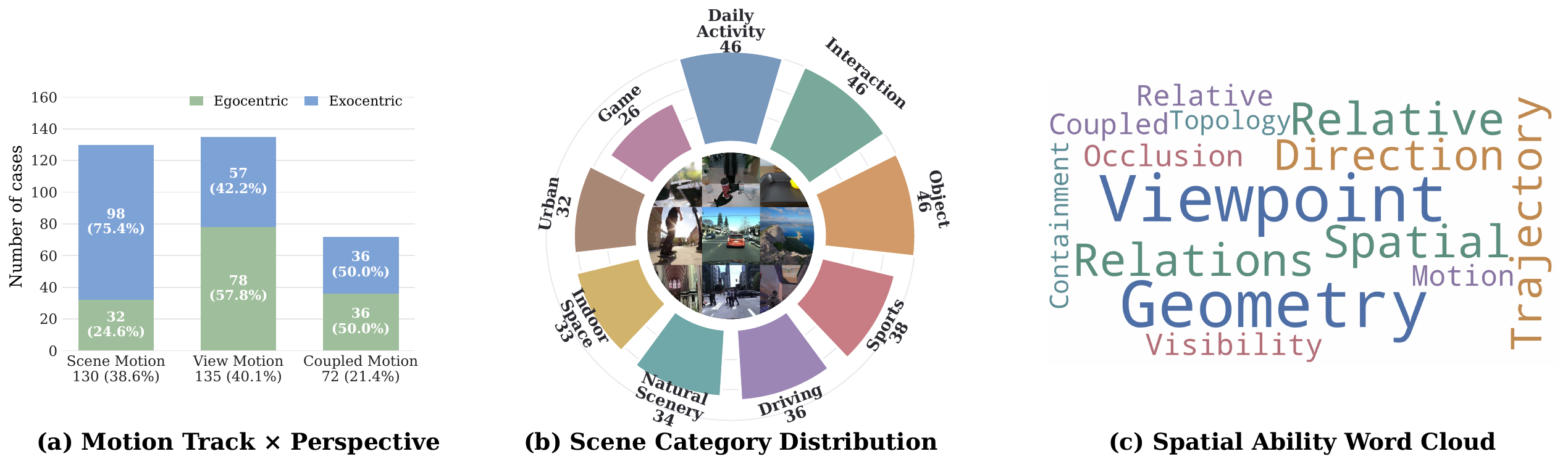}
    \caption{Statistics of MTS-Bench. (a) Motion tracks across two perspectives. (b) Nine scene categories, with radial bar height indicating case counts. (c) Spatial-ability word cloud, with word size proportional to annotation frequency. Spatial abilities are multi-label.}
    \label{fig:spavobench_statistics}
    \vspace{-4mm}

\end{figure*}

MTS-Bench contains \textbf{337 annotated cases} drawn from 12 existing video datasets and benchmarks \citep{chen2024panda,park2026vgenst,zhou2026pai,li2026sekai,wang2026wisa,wang2026spatialvid,grauman2022ego4d,motamed2026generative,nam2026worldcam,wang2026spatialvid,kim2019grounding,grauman2024ego}. A case pairs a selected initial state with a task-specific intervention. Some source videos contribute multiple cases at different moments or events. The collection includes captured footage, game environments, and synthetic or AI-generated videos across nine scene categories (Figure~\ref{fig:spavobench_statistics}). Source continuations support curation of the intended transition but do not define a unique future. At evaluation time, the scorer judges the generated video against the task and rubric; it does not compare pixels with the source continuation.

We retain cases with identifiable entities and initial spatial relations, an observable intervention-induced change, and an instruction that specifies the intervention without narrating the full spatial evolution. We exclude shot cuts, severe blur or camera shake, ambiguous motion subjects, insufficient initial context, and near-duplicates. Each retained case is manually reviewed for an unambiguous initial state, intervention, and evaluable spatial change.

\subsection{Fine-Grained Spatial Taxonomy}
\label{sec:spatial_taxonomy}

Each case receives one motion-track label and one or more spatial-ability labels. Tracks describe \emph{what drives the spatial change}, whereas abilities describe \emph{which spatial properties are involved}. The evaluation dimensions in Sec.~\ref{sec:eval_dimensions} instead assess different aspects of success on the resulting task.

\textbf{Motion tracks.}
\emph{Scene Motion} concerns moving entities under a fixed or mildly moving viewpoint. \emph{View Motion} concerns viewpoint or ego-motion, while \emph{Coupled Motion} concerns joint scene and viewpoint motion whose relative effects are part of the task. Incidental camera drift does not qualify as Coupled Motion: the joint effect must matter to the required spatial change.

\textbf{Spatial abilities.}
\emph{Viewpoint Geometry} concerns perspective, parallax, and scene layout under viewpoint changes. \emph{Relative Spatial Relations} concerns relations such as left/right, front/behind, and near/far. \emph{Direction and Trajectory} concerns motion direction and paths, while \emph{Visibility and Occlusion} concerns how entities become hidden or revealed. \emph{Relative and Coupled Motion} concerns relative movement among entities or between entities and the observer. \emph{Topology and Containment} concerns connectivity and inside/outside relations. The driving example is Coupled Motion, involving relative relations and coupled motion: IF checks acceleration, SCP checks the shrinking gap, and DSC checks coherent identities and trajectories. 

\subsection{Task Definition and Evaluation Boundary}
\label{sec:task_definition}

\textbf{What counts as a spatial consequence?}
We use \emph{spatial state} to refer to task-relevant entities and their geometric, visibility, and topological relations over time. A consequence criterion concerns a change supported by the initial context and intervention, even when its realization is not narrated in the prompt. This permits different valid trajectories while testing a shared relational outcome. A hidden rubric is therefore not a requirement to reproduce incidental details of the source video.

\textbf{Model-visible input and evaluator-only criteria.}
I2V inputs contain an initial image and three model-visible fields: \textbf{Perspective}, \textbf{Camera Constraint}, and \textbf{Intervention}. These specify the viewing perspective, viewpoint behavior, and action or event. T2V replaces the image with the description of the initial entities, relations, scene structure, and motion states. The model receives the initial state and instruction; the case-specific scoring rubric is supplied to the evaluator. Both input formats allow explicit task goals but do not narrate the full spatial evolution. SCP assesses additional task-supported consequences not directly specified in the prompt; TSC assesses completion for endpoint-based tasks, including those with explicit goals. For example, ``Open the topmost drawer with the right hand'' specifies the actor and action. The evaluator additionally checks outward drawer displacement relative to the cabinet and coherent drawer--cabinet geometry. 
\rev{While IF and SCP exhibit a causal relationship and frequently depend on overlapping visual evidence, they capture fundamentally distinct dimensions of spatial evolution. 
For instance, in the pepper cutting task (Figure~\ref{fig:case_pepper}), IF evaluates the execution of the cut, whereas SCP measures the resulting shapes and spatial arrangement of the separated pieces.}
These requirements distinguish the visible manipulation, its spatial consequences, and consistency through time (Figures~\ref{fig:case_drawer} and~\ref{fig:case_pepper}).

The 337 I2V/T2V pairs share intervention, perspective, and camera constraint. 
The fixed 150-case evaluation subset covers all nine scene categories, three tracks, two perspectives, and six abilities; 187 cases remain outside the main comparison.
\rev{Human ratings cover the evaluation subset of 150 cases. Of these, 40 cases support calibration development and auditing, while the remaining 110 cases serve to validate the frozen calibration}
(Sec.~\ref{sec:eval-calibration}; Appendix~\ref{app:dataset}).

%

\section{The MTS-Bench Evaluation Suite}
\label{sec:evaluation-suite}


\subsection{Dimensions and Rubrics}
\label{sec:eval_dimensions}

The six spatial abilities specify \emph{what} spatial content is probed, whereas the evaluation dimensions specify \emph{how} successful evolution is assessed. Each modality has five dimensions (Table~\ref{tab:eval_dimensions}): I2V uses Initial Spatial State Preservation (ISP), T2V uses Initial Spatial State Realization (ISR), and both share IF, SCP, DSC, and TSC. The dimensions answer different questions about the same video; a failure can affect more than one dimension, so the scores are not assumed independent.

Dimension applicability is annotated before inspecting outputs and shared across generators. Missing targets, unexecuted actions, incorrect relations, and artifacts that prevent the required spatial evidence are graded as task failures. Only genuine evaluator-side evidential insufficiency is \emph{unjudgeable}; these entries receive no score and are excluded under the common-support rule (Sec.~\ref{sec:eval-aggregation}).

\begin{table}[t]
\centering
\caption{\textbf{Evaluation dimensions.} I2V uses ISP and T2V uses ISR; both share IF, SCP, DSC, and TSC. Each score isolates one aspect of task success.}
\label{tab:eval_dimensions}
\begingroup
\fontsize{9}{10.5}\selectfont
\color{benchNavy}
\setlength{\tabcolsep}{5pt}
\renewcommand{\arraystretch}{1.13}
\arrayrulecolor{benchRule}
\begin{tabularx}{\linewidth}{@{}>{\raggedright\arraybackslash}p{0.30\linewidth}c>{\raggedright\arraybackslash}X@{}}
\toprule
\rowcolor{benchBlue}
\textbf{Dimension} & \textbf{Input} & \textbf{Evaluation criterion} \\
\textbf{Initial Spatial State\newline Preservation} (ISP) & I2V & Early frames preserve the image's entities, relations, visibility, topology, and viewpoint. \\
\rowcolor{benchStripe}
\textbf{Initial Spatial State\newline Realization} (ISR) & T2V & Establish the text-specified entities, counts, relations, topology, viewpoint, and motion state. \\
\midrule
\textbf{Spatial Instruction\newline Following} (IF) & Both & Execute the requested action with the specified actor, direction, viewpoint, and event order. \\
\rowcolor{benchPresent}
\textbf{Spatial Consequence\newline Prediction} (SCP) & Both & Realize task-supported changes in relative position, depth, visibility, topology, or coupled motion. \\
\textbf{Dynamic Spatial\newline Consistency} (DSC) & Both & Maintain coherent identities, trajectories, relations, occlusion, and camera--object geometry over time. \\
\rowcolor{benchStripe}
\textbf{Terminal State\newline Completion} (TSC) & Both & Reach the required terminal spatial state within the generation horizon. \\
\bottomrule
\end{tabularx}
\endgroup
\vspace{-3mm}
\end{table}

\subsection{Proprietary VLM Evaluator}
\label{sec:eval-proprietary}

Figure~\ref{fig:mts_evaluation_workflow} summarizes the scoring workflow. GPT-5.6 Sol scores one anonymous video per request against the task context and case-specific rubric, with the input image for I2V or initial-state text for T2V. It returns five separate grades from chronological video observations. General visual quality matters only where it affects the required spatial evidence. Prompts, model configuration, and temporal sampling are fixed within each modality (Appendix~\ref{app:evaluator_prompt}).

For modality $t$, generator $m$, case $i$, and dimension $d$, the evaluator
returns a coarse level $\ell_{t,m,i,d}\in\{0,1,2,3\}$ and a within-level value
$u_{t,m,i,d}\in[0,1)$. The four levels denote critical failure, limited success,
mostly successful performance, and full satisfaction, respectively. The
continuous evaluator input used by some calibration candidates is
\begin{equation}
q_{t,m,i,d}=\ell_{t,m,i,d}+u_{t,m,i,d}.
\label{eq:eval-raw-q}
\end{equation}
The value $q\in[0,4)$ refines the level; it is not a human-scale $0$--$3$ grade. Responses also record evidence, issue labels, and confidence for auditing; confidence is not a score multiplier.

\subsection{Selective Dimension-wise Calibration}
\label{sec:eval-calibration}


\textbf{Human Annotation.}
\rev{We collect absolute ratings on a 0 to 3 scale for 1,420 generated videos across 150 cases. 
A primary annotator evaluates the videos using fixed case-specific rubrics, without access to generator identities or Sol scores. 
To assess agreement between annotators, two additional individuals independently evaluate a uniformly sampled subset of 150 videos (75 per modality).
From the total 150 cases,we allocate 40 cases per modality for calibration development and auditing. Each allocated case includes at least four videos sampled from low, middle, and high raw Sol score intervals.
Upon audit acceptance, the selected mappings are refitted on these 40 cases and frozen.
The remaining 110 cases per modality serve to evaluate the frozen calibration on unseen data.}

\textbf{Candidate mappings.}
We choose the numerical mapping separately for each modality--dimension pair.
Candidates comprise the unmodified coarse level, monotone ordinal calibration
on $\ell$ or $q$, and isotonic regression on $q$. Ordinal calibration predicts an expected human grade through an ordered-logit model \citep{mccullagh1980regression}; isotonic regression fits a bounded, nondecreasing map \citep{de2010isotone}. Each case--dimension group receives equal total fitting weight, and generator identity is not an input. Appendix~\ref{app:eval-ordinal} specifies the mappings and their properties.

\textbf{Selection and audit.}
Candidates are compared using source-grouped cross-validation within the
development subset. Selection prioritizes mean absolute error (MAE) of the
continuous grade, with a guardrail on severe absolute errors of at least two
grade units. A selected candidate is fitted on development data
and checked on the separate audit subset. When calibration is unsupported or fails the audit, a dimension retains its raw level. Following acceptance, the
mapping family is frozen and its parameters are refitted using all 40 annotated
cases. Audit results describe the development-fitted mapping, not an evaluation
of the final refit on its training labels. The four deployed mappings reduce audit MAE by 19.8--30.7\%; the other six modality--dimension pairs retain raw levels (Appendix~\ref{app:dimension_alignment}). Mathematical properties and the scope
of this validation are detailed in Appendix~\ref{app:statistical-rationale}.

\subsection{Final Scores and Aggregation}
\label{sec:eval-aggregation}

Let $F_{t,d}(\ell,u)\in[0,3]$ denote the selected rule: it returns $\ell$ for an
uncalibrated dimension, an expected human grade for an ordinal candidate, or the isotonic prediction. 
The per-video dimension score is
\begin{equation}
s_{t,m,i,d}=\frac{100}{3}F_{t,d}(\ell_{t,m,i,d},u_{t,m,i,d}).
\label{eq:eval-final-score}
\end{equation}
Calibrated predictions are not rounded back to integer levels. 

For the generators compared in a table, let $\mathcal C_{t,d}$ contain the
cases where dimension $d$ is applicable and every generator has a valid score.
We use this common support separately for each dimension and macro-average
over cases, then over the five dimensions $\mathcal D_t$:
\begin{equation}
\begin{aligned}
D_{t,m,d}&=\frac{1}{|\mathcal C_{t,d}|}
            \sum_{i\in\mathcal C_{t,d}}s_{t,m,i,d},\ 
\mathrm{Overall}_{t,m}&=\frac{1}{5}\sum_{d\in\mathcal D_t}D_{t,m,d}.
\end{aligned}
\label{eq:eval-aggregation}
\end{equation}
TSC therefore contributes through its endpoint-applicable cases rather than
through zero-filled entries. A score is undefined when its
required support is empty. Overall is an equal-weight summary of five rubric scores, not a probability of task success. Because applicable support and numerical mappings differ across dimensions, an IF--SCP contrast is descriptive and need not correspond to a paired within-video difference.

Uncertainty is assessed by paired source-group resampling for calibration
comparisons, and separately by resampling calibration sources or benchmark
sources for final score estimates. Table~\ref{tab:main_results} reports point estimates; small differences do not establish resolved rankings. Calibration preserves weak ordering under a fixed map, but can introduce ties and change rankings after aggregation. Appendix~\ref{app:statistical-rationale} specifies the resampling protocol and its scope.
\section{Experiments}
\label{sec:experiments}
\definecolor{resultBest}{HTML}{A9D18E}
\definecolor{resultSecond}{HTML}{E2EFDA}
\definecolor{resultGroup}{HTML}{EEF0F3}
\definecolor{gapPositive}{HTML}{AD593B}
\definecolor{gapNegative}{HTML}{326EA5}
\begin{table*}[t]
\centering
\caption{\textbf{Generator results on 150 cases.} \protect\colorbox{resultBest}{Top 1} and \protect\colorbox{resultSecond}{Top 2} are highlighted per performance metric within each model group. Scores: 0--100; $\uparrow$: higher is better. ISP/ISR: I2V/T2V initial-state score. Each dimension uses its applicable common support. IF$-$SCP: \textcolor{gapPositive}{positive} / \textcolor{gapNegative}{negative} gap.}
\vspace{-1mm}
\label{tab:main_results}
\label{tab:main_i2v}
\label{tab:main_t2v}
\vspace{1pt}
{\fontsize{9}{10.3}\selectfont
\color{black}
\arrayrulecolor{black}
\setlength{\tabcolsep}{3.8pt}
\renewcommand{\arraystretch}{0.9}
\begin{tabularx}{\textwidth}{@{}>{\raggedright\arraybackslash}Xccccccc@{}}
\toprule[0.6pt]
\textbf{Model} & \textbf{Initial} & \multicolumn{3}{c}{\textbf{Spatial evolution}} & \textbf{Endpoint} & \textbf{Overall} & \textbf{Diagnostic} \\
\cmidrule(lr){3-5}
 & ISP/ISR$\uparrow$ & IF$\uparrow$ & SCP$\uparrow$ & DSC$\uparrow$ & TSC$\uparrow$ & Overall$\uparrow$ & IF$-$SCP \\
\midrule[0.4pt]
\rowcolor{resultGroup}[0pt][0pt]
\multicolumn{8}{@{}l@{}}{\textbf{Image-to-video (I2V)}\quad\textit{Proprietary models}} \\
\modellink {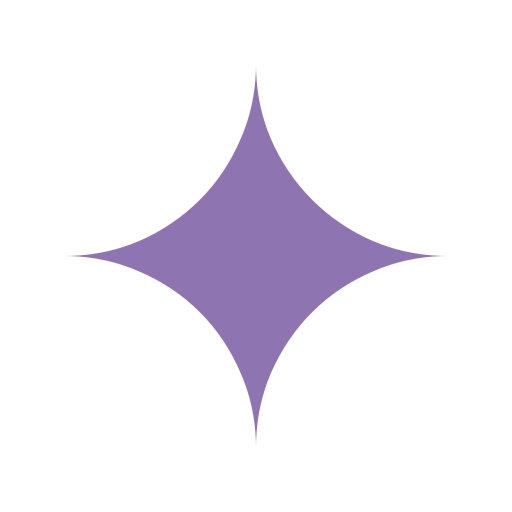} {Gemini Omni Flash} {https://deepmind.google/models/gemini-omni/} & \cellcolor{resultSecond}94.20 & \cellcolor{resultBest}80.19 & \cellcolor{resultBest}56.23 & 59.02 & \cellcolor{resultBest}67.68 & \cellcolor{resultBest}71.46 & \textcolor{gapPositive}{+23.96} \\
\modellink {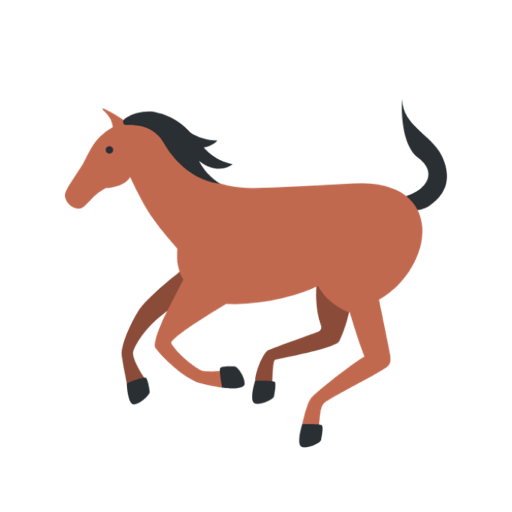} {Happy Horse 1.1} {https://developer.aliyun.com/article/1742768} & 92.51 & \cellcolor{resultSecond}78.74 & \cellcolor{resultSecond}55.77 & \cellcolor{resultSecond}59.25 & \cellcolor{resultSecond}65.66 & \cellcolor{resultSecond}70.39 & \textcolor{gapPositive}{+22.97} \\
\modellink {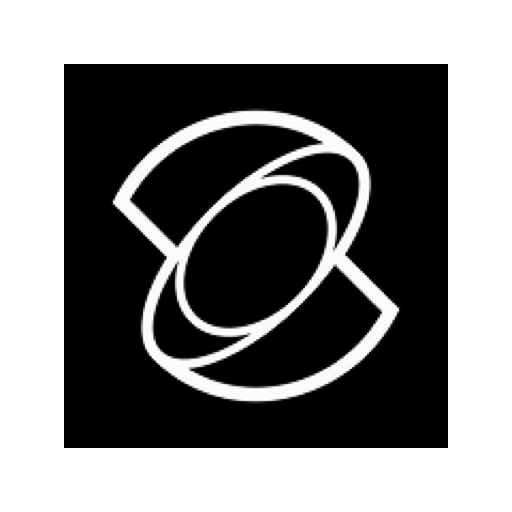} {Kling 3.0 Standard} {https://kling.ai/} & \cellcolor{resultBest}94.93 & 76.57 & 54.84 & \cellcolor{resultBest}59.93 & 47.47 & 66.75 & \textcolor{gapPositive}{+21.73} \\
\modellink {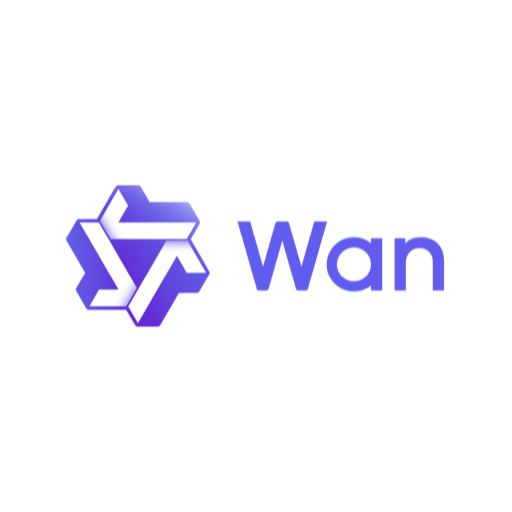} {Wan 2.6} {https://wan.video/} & 93.00 & 70.29 & 54.64 & 58.77 & 60.61 & 67.46 & \textcolor{gapPositive}{+15.65} \\
\midrule[0.35pt]
\rowcolor{resultGroup}[0pt][0pt]
\multicolumn{8}{@{}l@{}}{\textit{Open-weight models}} \\
\modellink {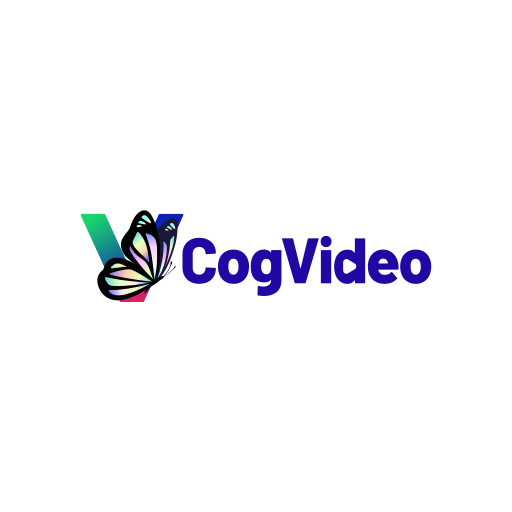} {CogVideoX-5B} {https://arxiv.org/abs/2408.06072} & 91.30 & 39.13 & 44.78 & 53.37 & 19.19 & 49.56 & \textcolor{gapNegative}{-5.65} \\
\modellink {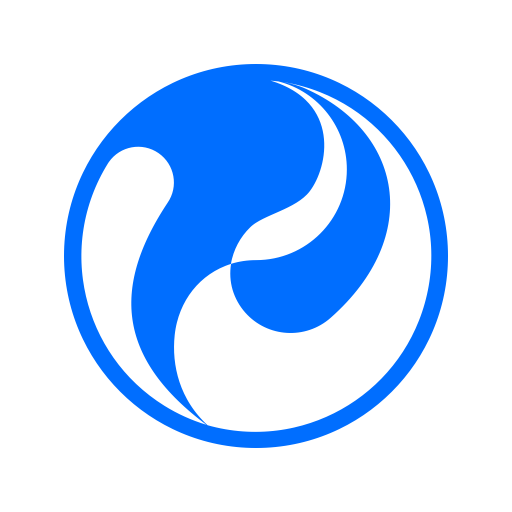} {HunyuanVideo-1.5} {https://arxiv.org/abs/2511.18870} & 89.86 & 58.94 & 51.05 & 56.30 & 37.37 & 58.70 & \textcolor{gapPositive}{+7.89} \\
\modellink {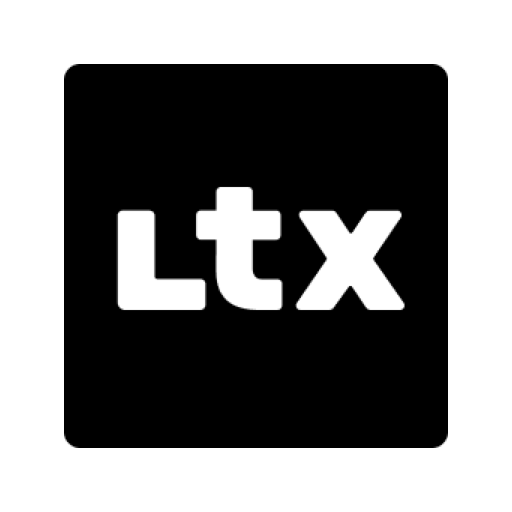} {LTX-2.5} {https://arxiv.org/abs/2601.03233} & 92.03 & \cellcolor{resultSecond}63.29 & \cellcolor{resultSecond}51.65 & \cellcolor{resultSecond}58.94 & \cellcolor{resultSecond}43.43 & \cellcolor{resultSecond}61.87 & \textcolor{gapPositive}{+11.64} \\
\modellink {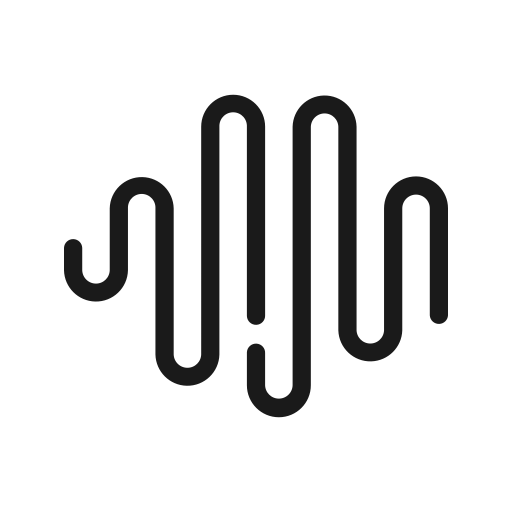} {MiniMax H3} {https://www.minimax.io/blog/minimax-h3} & \cellcolor{resultBest}93.48 & \cellcolor{resultBest}72.46 & \cellcolor{resultBest}54.20 & \cellcolor{resultBest}59.20 & \cellcolor{resultBest}62.63 & \cellcolor{resultBest}68.39 & \textcolor{gapPositive}{+18.26} \\
\modellink {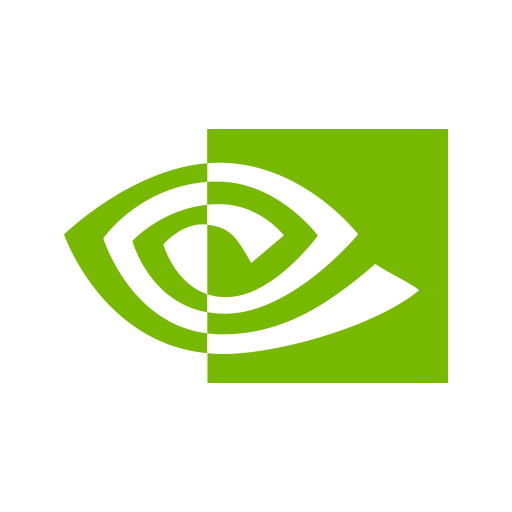} {Cosmos 3 Super} {https://arxiv.org/abs/2606.02800} & \cellcolor{resultSecond}92.75 & 60.39 & 50.83 & 58.21 & 36.36 & 59.71 & \textcolor{gapPositive}{+9.56} \\
\midrule[0.35pt]
\rowcolor{resultGroup}[0pt][0pt]
\multicolumn{8}{@{}l@{}}{\textbf{Text-to-video (T2V)}\quad\textit{Proprietary models}} \\
\modellink {figures/model_icons/gemini.png} {Gemini Omni Flash} {https://deepmind.google/models/gemini-omni/} & \cellcolor{resultBest}88.50 & \cellcolor{resultBest}77.23 & \cellcolor{resultBest}62.44 & \cellcolor{resultBest}71.40 & \cellcolor{resultBest}61.91 & \cellcolor{resultBest}72.30 & \textcolor{gapPositive}{+14.79} \\
\modellink {figures/model_icons/happyhorse.png} {Happy Horse 1.1} {https://developer.aliyun.com/article/1742768} & 84.27 & \cellcolor{resultSecond}72.30 & \cellcolor{resultSecond}60.31 & 69.76 & \cellcolor{resultSecond}57.14 & \cellcolor{resultSecond}68.76 & \textcolor{gapPositive}{+11.99} \\
\modellink {figures/model_icons/kling.png} {Kling 3.0 Standard} {https://kling.ai/} & 35.68 & 65.49 & 55.69 & 59.37 & 48.81 & 53.01 & \textcolor{gapPositive}{+9.80} \\
\modellink {figures/model_icons/wan.png} {Wan 2.6} {https://wan.video/} & \cellcolor{resultSecond}85.21 & 61.74 & 56.97 & \cellcolor{resultSecond}70.48 & 35.71 & 62.02 & \textcolor{gapPositive}{+4.77} \\
\midrule[0.35pt]
\rowcolor{resultGroup}[0pt][0pt]
\multicolumn{8}{@{}l@{}}{\textit{Open-weight models}} \\
\modellink {figures/model_icons/cogvideox.png} {CogVideoX-5B} {https://arxiv.org/abs/2408.06072} & 70.19 & 37.32 & 47.10 & 63.50 & 7.14 & 45.05 & \textcolor{gapNegative}{-9.78} \\
\modellink {figures/model_icons/hunyuan.png} {HunyuanVideo-1.5} {https://arxiv.org/abs/2511.18870} & 71.60 & 51.88 & 52.29 & \cellcolor{resultSecond}67.44 & \cellcolor{resultSecond}32.14 & 55.07 & \textcolor{gapNegative}{-0.41} \\
\modellink {figures/model_icons/ltx.png} {LTX-2.5} {https://arxiv.org/abs/2601.03233} & \cellcolor{resultBest}82.86 & \cellcolor{resultSecond}58.45 & \cellcolor{resultSecond}55.14 & 67.40 & 30.95 & \cellcolor{resultSecond}58.96 & \textcolor{gapPositive}{+3.31} \\
\modellink {figures/model_icons/minimax.png} {MiniMax H3} {https://www.minimax.io/blog/minimax-h3} & \cellcolor{resultSecond}82.39 & \cellcolor{resultBest}64.55 & \cellcolor{resultBest}58.22 & \cellcolor{resultBest}70.74 & \cellcolor{resultBest}41.67 & \cellcolor{resultBest}63.51 & \textcolor{gapPositive}{+6.33} \\
\bottomrule[0.6pt]
\end{tabularx}
}
\vspace{-5mm}
\end{table*}

The experiments ask three questions: where do instruction execution and spatial outcomes diverge (Table~\ref{tab:main_results}), how do failures vary with task structure (Figure~\ref{fig:fine_grained_analysis}), and how reliably does the evaluator measure them (Table~\ref{tab:vlm_human_alignment})?

\subsection{Experimental Setup}
\label{sec:experimental_setup}

\textbf{Models.}
We evaluate nine I2V generators and the same set in T2V except NVIDIA Cosmos 3 Super (Table~\ref{tab:main_results}). The suite includes both hosted proprietary systems and open-weight models deployed with their official checkpoints and inference interfaces. Within each modality, all models receive the same task input and we retain each model's native generation settings closest to the target horizon rather than retiming the outputs. Exact generator endpoints, checkpoints, requested output specifications,
and inference settings are provided in Appendix~\ref{app:reproducibility}.

\textbf{Evaluation Split.}
We use the fixed 150-case subset in Sec.~\ref{sec:task_definition} and the frozen scoring policy in Sec.~\ref{sec:eval-calibration}. The 40 human-annotated cases per modality support calibration development and auditing; accepted mapping families are refitted on all 40 before scoring the main comparison. Dimension scores use applicable common support.

\subsection{Main Results}
\label{sec:main_results}

\begin{figure*}[t]
    \centering
    \includegraphics[width=\textwidth]{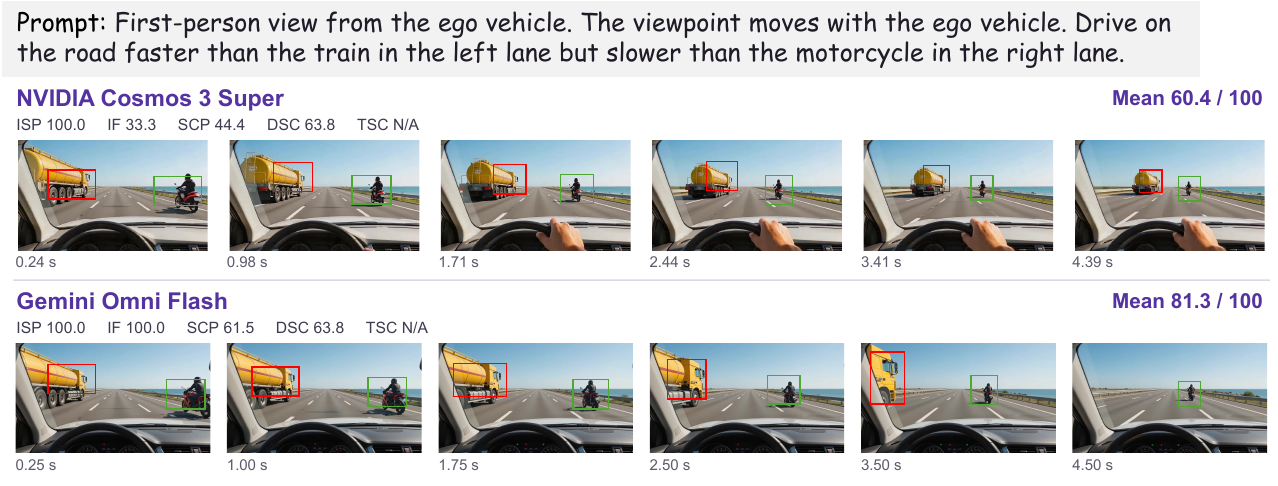}
    \caption{
    \textbf{Example of a violated relative-motion relation.}
    Both generators receive the same instruction.
    For NVIDIA Cosmos 3 Super, the train remains ahead and moves farther forward
    relative to the ego view in the later frames (2.44--4.39\,s), contrary to the
    required ego--train speed relation.
    In contrast, Gemini Omni Flash progressively passes the train, which exits the
    left side of the view by 4.50\,s, while the faster motorcycle remains ahead.
    Red and green boxes mark the train and motorcycle, respectively.
    The two outputs receive IF/SCP scores of 33.3/44.4 and 100.0/61.5,
    respectively.
    }
    \label{fig:matched_relation_violation}
    \vspace{-4mm}
\end{figure*}

\textbf{Action and consequence scores diverge.}
Table~\ref{tab:main_results} compares nine I2V and eight T2V generators. Gemini Omni Flash has the highest Overall point estimate in both modalities, followed by Happy Horse 1.1; MiniMax H3 leads the open-weight systems. For Gemini, IF exceeds SCP by \textbf{23.96 points in I2V} (80.19 vs.\ 56.23) and \textbf{14.79 points in T2V} (77.23 vs.\ 62.44). All four proprietary generators show a positive IF--SCP gap in each modality. As defined in Sec.~\ref{sec:eval-aggregation}, these gaps compare aggregate rubric scores. They do not estimate how often an individual video executes an action but fails its consequence. Figure~\ref{fig:matched_relation_violation} provides a matched example:
under the same relative-speed instruction, one generation violates the required
relation between ego vehicle and train in specific later frames, whereas the other realizes the
corresponding spatial evolution. The examples in Appendix~\ref{app:representative_cases} also show the corresponding behavior: an action can be recognizable while its required spatial outcome is absent or incomplete.

\textbf{Uncertainty.}
Paired source-group bootstrap intervals
(10,000 replicates; deployed calibration held fixed)
support the main instruction--consequence contrast.
The pointwise 95\% CI for IF--SCP lies entirely above zero for
8/9 I2V generators and 5/8 T2V generators.
For Gemini Omni Flash, the gap is
$24.0$ [19.6, 28.0] in I2V and
$14.8$ [10.4, 18.9] in T2V.
Its Overall score is
$71.5$ [67.6, 74.9] for I2V and
$72.3$ [68.2, 76.3] for T2V.
We treat the reported model ordering as a point-estimate ranking and
do not use these marginal intervals to claim pairwise superiority.
Full generator-level intervals are reported in
Appendix~\ref{app:eval-validation}.

\textbf{Similar totals conceal different failure profiles.}
Kling 3.0 Standard and Wan 2.6 differ by only 0.71 I2V Overall points, yet Kling scores 6.28 points higher on IF and 13.14 lower on TSC. I2V initial-state preservation is uniformly high (89.86--94.93), while evolution and completion vary substantially; T2V initial-state realization spans 35.68--88.50. These dimension profiles identify different weaknesses that the Overall score compresses. Reporting the component scores is therefore necessary to interpret similar totals.

\subsection{Fine-Grained Spatial Analysis}
\label{sec:fine_grained_analysis}

We analyze spatial abilities, motion tracks and viewpoints, and initialization modalities; Appendix~\ref{app:additional_results} adds qualitative cases and comparisons with conventional metrics.

\begin{figure*}[ht!]
    \centering
    \includegraphics[width=\textwidth]{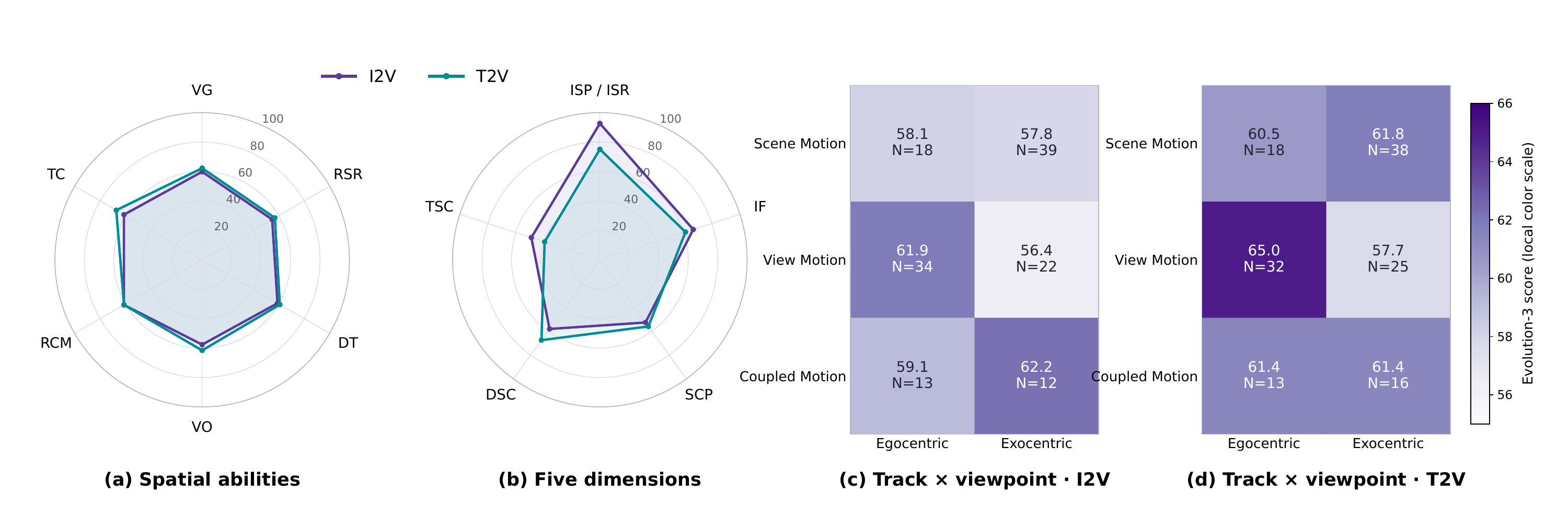}
    \caption{Fine-grained analysis of MTS-Bench.
    (a) Spatial abilities: viewpoint geometry (VG), relative relations (RSR), direction/trajectory (DT), visibility/occlusion (VO), relative/coupled motion (RCM), and topology/containment (TC).
    (b) Five-dimension profiles.
    (c)--(d) Track $\times$ viewpoint means of IF, SCP, and DSC (Evolution-3), with case counts $N$.}
    \label{fig:fine_grained_analysis}
    \vspace{-2mm}
\end{figure*}

\textbf{Spatial abilities.}
Figure~\ref{fig:fine_grained_analysis}(a) shows relatively similar aggregate scores across the six abilities. This summary motivates examining motion source and viewpoint jointly for more specific contrasts. Because ability labels are nonexclusive, these profiles summarize overlapping case groups rather than independent tests of six isolated capacities.

\textbf{Motion tracks and viewpoints.}
The largest ego--exo contrast occurs in View Motion: exocentric scores are 5.5 points lower in I2V and 7.3 lower in T2V (Figure~\ref{fig:fine_grained_analysis}(c)--(d)). Other tracks show smaller or reversed contrasts. This pattern motivates reporting track and viewpoint jointly. Differences in case composition prevent attributing the contrast to viewpoint alone.

\textbf{Visual versus textual initialization.}
Figure~\ref{fig:fine_grained_analysis}(b) shows a higher aggregate DSC score for T2V. At the model level, seven of the eight generators evaluated in both modalities also show this pattern (Table~\ref{tab:main_results}). The modalities differ in input representation, valid support, and some calibration mappings, so these scores describe complementary performance profiles and do not isolate a causal effect of textual versus visual conditioning.


\subsection{\rev{Evaluator Reliability and Human Agreement}}
\label{sec:vlm_human_alignment}

\begingroup
\begin{wraptable}{r}{0.61\textwidth}
\vspace{-8pt}
\captionsetup{font=small,skip=4pt}
\caption{\textbf{Raw VLM--human alignment.} Bold: best per modality; blue: deployed scorer.}
\label{tab:vlm_human_alignment}
\begingroup
\fontsize{8}{9.5}\selectfont
\color{benchNavy}
\arrayrulecolor{benchRule}
\setlength{\tabcolsep}{2.2pt}
\renewcommand{\arraystretch}{1.08}
\begin{tabularx}{\linewidth}{@{}lrrrr>{\centering\arraybackslash}X@{}}
\toprule
\rowcolor{benchBlue}
\textbf{Evaluator} & \textbf{MAE}$\downarrow$ & \textbf{Dir.}$\uparrow$ & \textbf{Tie}$\downarrow$ & $\boldsymbol{\rho}\uparrow$ & \textbf{95\% CI} \\
\midrule
\rowcolor{benchBlue}
\multicolumn{6}{l}{\textcolor{benchNavy}{\textbf{I2V}}} \\
\rowcolor{benchHighlight}
\textbf{GPT-5.6 Sol} & \textbf{0.769} & \textbf{61.0} & \textbf{3.2} & \textbf{0.678} & \textcolor{black!65}{[0.24, 0.92]} \\
GPT-5.6 Luna & 0.849 & 55.5 & 9.1 & 0.485 & \textcolor{black!65}{[-0.02, 0.87]} \\
\rowcolor{benchStripe}
Gemini 3.5 Flash & 0.816 & 50.0 & 23.2 & 0.517 & \textcolor{black!65}{[0.15, 0.87]} \\
Qwen3-VL-8B-Instruct & 1.089 & 30.1 & 49.8 & 0.150 & \textcolor{black!65}{[-0.07, 0.62]} \\
\rowcolor{benchStripe}
InternVL3.5-8B & 1.054 & 29.4 & 51.8 & 0.067 & \textcolor{black!65}{[-0.20, 0.55]} \\
\addlinespace[2pt]
\rowcolor{benchMotion}
\multicolumn{6}{l}{\textcolor{benchNavy}{\textbf{T2V}}} \\
\rowcolor{benchHighlight}
\textbf{GPT-5.6 Sol} & \textbf{0.743} & \textbf{70.2} & \textbf{3.0} & 0.826 & \textcolor{black!65}{[0.48, 0.93]} \\
GPT-5.6 Luna & 0.789 & 65.8 & 5.7 & 0.762 & \textcolor{black!65}{[0.38, 0.93]} \\
\rowcolor{benchStripe}
Gemini 3.5 Flash & 0.855 & 57.7 & 21.7 & 0.786 & \textcolor{black!65}{[0.50, 0.93]} \\
Qwen3-VL-8B-Instruct & 0.989 & 30.3 & 56.8 & \textbf{0.952} & \textcolor{black!65}{[0.36, 0.98]} \\
\rowcolor{benchStripe}
InternVL3.5-8B & 1.033 & 30.7 & 54.1 & 0.738 & \textcolor{black!65}{[0.29, 0.92]} \\
\bottomrule
\end{tabularx}
\endgroup
\vspace{-7pt}
\end{wraptable}

\raggedright

\textbf{Video-level alignment.}
In Table~\ref{tab:vlm_human_alignment}, GPT-5.6 Sol has the lowest MAE and highest direction accuracy in both modalities on its valid matched support. However, its raw MAE remains 0.769/0.743 and direction accuracy 61.0\%/70.2\% in I2V/T2V. These residual errors motivate selective calibration and qualify the benchmark scores.

\textbf{Aggregate agreement.} The distinction between evaluation levels is especially clear for Qwen3-VL-8B-Instruct on T2V: its generator-level $\rho$ is 0.952, yet direction accuracy is 30.3\% and the tie rate is 56.8\%. A scorer can therefore recover an aggregate ordering while failing to distinguish many videos within a case. Evaluators use their own valid matched support, and ranking intervals are broad; this comparison describes their observed alignment rather than a paired superiority test. Calibration addresses numerical score levels. It cannot repair an incorrectly ordered pair, which makes discrimination a separate requirement for a useful evaluator.

\begingroup
\begin{wraptable}{r}{0.48\textwidth}
\vspace{-8pt}
\captionsetup{font=small,skip=4pt}
    \centering
    \caption{\rev{
    Calibration transfer across cases and generators.
    MAE is measured on a 0 to 3 scale and lower MAE is better.
    }}
    \label{tab:calibration_transfer}

    \begingroup
    \fontsize{8}{9.5}\selectfont
    \color{revisionblue}
    \arrayrulecolor{benchRule}
    \setlength{\tabcolsep}{2.2pt}
    \renewcommand{\arraystretch}{1.08}

    \begin{tabularx}{\linewidth}{@{}*{5}{>{\centering\arraybackslash}X}@{}}
        \toprule
        \rowcolor{benchBlue}
        \textbf{Mode} &
        \textbf{Dim.} &
        \textbf{Raw} &
        \textbf{Cal.} &
        $\boldsymbol{\Delta}$\textbf{MAE} \\
        \midrule

        \rowcolor{benchBlue}
        \multicolumn{5}{@{}l}{
            \textit{Unseen cases (frozen calibration)}
        } \\
        I2V & SCP & 0.952 & 0.835 &
        $-0.117$ \\
        \rowcolor{benchStripe}
        I2V & DSC & 1.020 & 0.836 &
        $-0.185$ \\
        T2V & SCP & 0.805 & 0.718 &
        $-0.087$ \\
        \rowcolor{benchStripe}
        T2V & DSC & 0.804 & 0.739 &
        $-0.065$ \\

        \midrule
        \rowcolor{benchBlue}
        \multicolumn{5}{@{}l}{
            \textit{Unseen generators (LOGO)}
        } \\
        I2V & All & 0.804 & 0.718 & $-0.086$ \\
        \rowcolor{benchStripe}
        T2V & All & 0.730 & 0.667 & $-0.063$ \\
        \bottomrule
    \end{tabularx}
    \endgroup
\vspace{-7pt}
\end{wraptable}

\raggedright

\rev{
\textbf{Inter-annotator agreement.}
Two additional evaluators independently rated 150 uniformly sampled videos (75 per modality) using the fixed rubrics.
We assessed agreement for both the rubric judgments on a 1 to 3 scale and the final video ratings on a 0 to 3 scale. For the rubric criteria, the ordinal Krippendorff's $\alpha$ reaches 0.841/0.822 in I2V/T2V. 
For the final ratings, the ordinal $\alpha$ is 0.626/0.555, with a mean pairwise QWK of 0.661/0.569 and an exact agreement of 54.78\%/52.13\%. Furthermore, 89.09\%/87.95\% of pairwise evaluations differ by at most one point. 
We detail the full agreement statistics in Appendix~\ref{app:human_iaa}.
}


\rev{
\textbf{Calibration transfer.}
We assess calibration transfer across cases and generators (Table~\ref{tab:calibration_transfer}). 
For case transfer, mappings fitted on the initial 40 cases are applied directly to 110 unseen cases per modality.
To assess generator transfer, we conduct an evaluation leaving one generator out (LOGO), omitting each target generator during calibration selection, audit acceptance, and final refitting. 
Calibration reduces MAE across all four modality and dimension pairs on novel cases and across all 9 I2V and 8 T2V unseen generators, proving robust generalization.
}

\textbf{Support and uncertainty.} \rev{
VLM comparisons use evaluator-specific valid human-matched
support.} MAE is case-balanced. Direction accuracy compares raw $q$ on human non-tied pairs. Ranking uses complete evaluator-specific 20-case support and four dimensions; intervals use a source-group bootstrap and do not establish pairwise superiority.

\par\endgroup

\section{Conclusion}

MTS-Bench tests whether an instructed intervention produces the spatial changes supported by its initial context. The 150-case evaluation exposes instruction--consequence score gaps; matched examples show recognizable actions with incomplete spatial outcomes. Component scores also distinguish failure profiles behind similar totals. This task design makes spatial consequence realization a concrete target for improving video generation.


\textbf{Scope and future work.}
\rev{
MTS-Bench establishes a structured framework to measure spatial evolution through rubrics tailored to each task and scoring aligned with human judgments.
Supplementary human annotations and validation on unseen data provide further evidence of scoring reliability.
Future work will explore more generalizable and robust assessment methods, alongside broader spatial scenarios and diverse generative models.
}

\subsection*{AI use statement}
Generative AI was used as an evaluation instrument: GPT-5.6 Sol assigned rubric-based scores to generated videos, and other VLMs were compared with human ratings, as detailed in Sections~\ref{sec:evaluation-suite}--\ref{sec:experiments} and Appendix~\ref{app:evaluator_analysis}. AI tools also assisted with code for video preprocessing and frame extraction, literature discovery, language editing, and revision of the manuscript's framing and interpretation of reported results. The scoring protocol, human comparison, calibration, and limitations of VLM judging are reported in the paper. The authors are responsible for checking AI-assisted code, numerical claims, citations, and writing against the recorded experiments and source literature, and take full responsibility for the final manuscript.

\subsection*{Reproducibility statement}
We provide the information needed to reproduce the benchmark construction,
evaluation, and analysis throughout the paper and appendices.
Dataset sources, curation criteria, spatial annotations, and evaluation
partitions are documented in Section~\ref{sec:dataset} and Appendix~\ref{app:dataset}.
The evaluator interface, rubric structure, scoring prompt, video-processing
procedure, and human-reference protocol are described in Section~\ref{sec:evaluation-suite} and
Appendix~\ref{app:evaluator_analysis}.
Calibration objectives, mapping properties, aggregation, and uncertainty
estimation are specified in Section~\ref{sec:evaluation-suite} and Appendix~\ref{app:statistical-rationale}.
Exact generator endpoints or checkpoints, requested output specifications,
and recorded inference settings are reported in Appendix~\ref{app:reproducibility}; parameters that
were not explicitly specified or could not be verified are marked as such
rather than inferred.
The complete evaluator prompts and evaluation code will accompany the
released benchmark materials.

\subsubsection*{Acknowledgments}
This work was supported in part by a Google Research Scholar Award and in part by an Amazon Research Award, with computational support from the NVIDIA Academic Grant Program, the AMD University Program (AUP) AI \& HPC Cluster, and Texas A\&M High Performance Research Computing (HPRC).

\bibliography{iclr2027_conference}
\bibliographystyle{iclr2027_conference}

\appendix
\section{Dataset Construction and Spatial Taxonomy}
\label{app:dataset}

\subsection{Data Sources, Manual Curation, and Spatial Annotation}
\label{app:data_curation}

\begin{wrapfigure}{r}{0.50\textwidth}
    \centering
    \vspace{-2.4em}
    \includegraphics[
        width=\linewidth,
        trim=8 5 8 5,
        clip
        ]{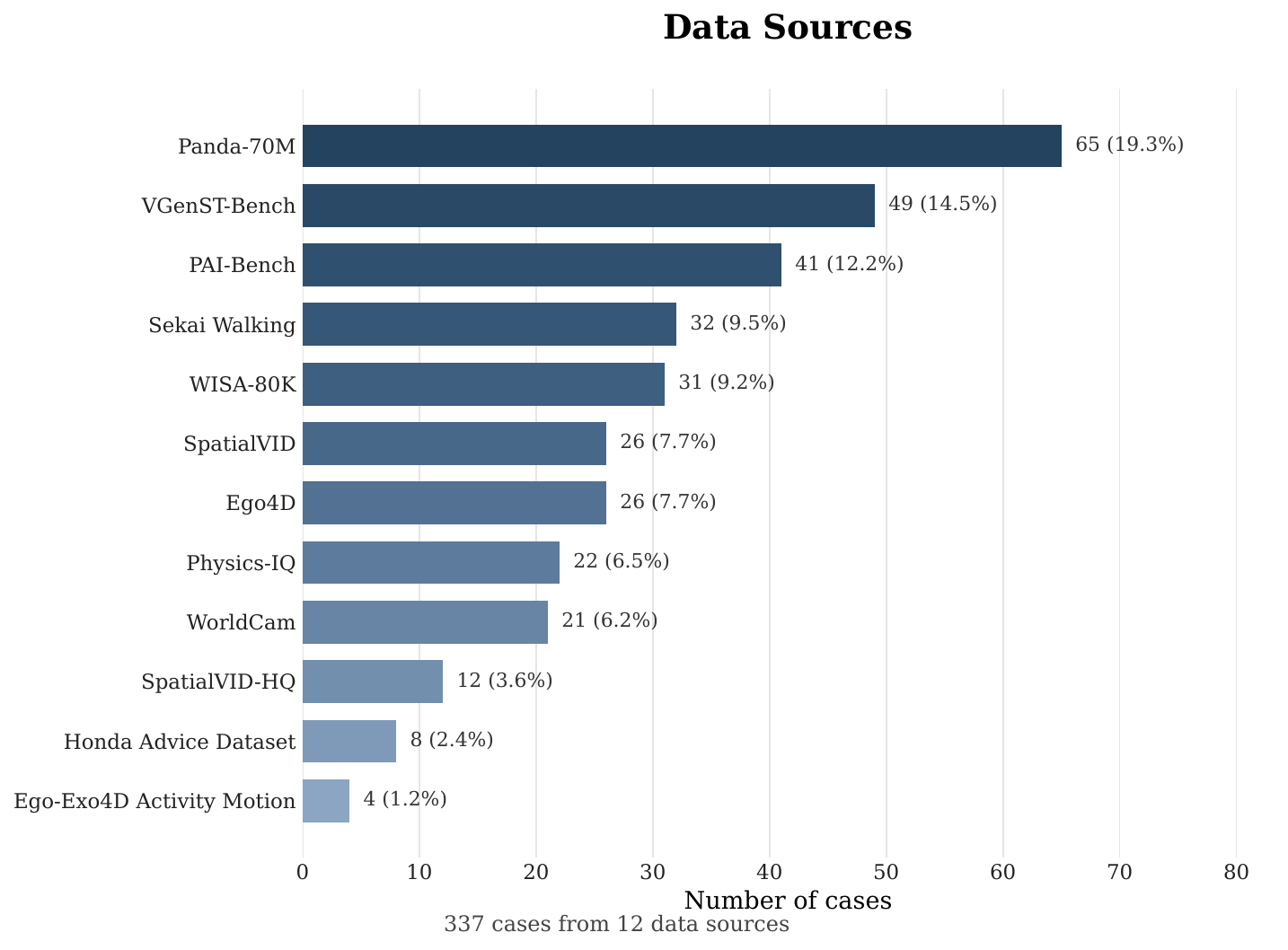}
    \caption{
    Distribution of the MTS-Bench cases across 12 source datasets and benchmarks.
    }
    \label{fig:app_data_sources}
    \vspace{-0.8em}
\end{wrapfigure}

MTS-Bench contains 337 benchmark cases collected from 12 existing video
datasets and benchmarks. As shown in Fig.~\ref{fig:app_data_sources}, the
collection draws from heterogeneous sources spanning captured footage, game
environments, and synthetic or AI-generated videos.

All cases were manually screened rather than automatically sampled. We retained
clips only when the task-relevant entities and initial spatial configuration were
identifiable, the action or event induced an observable spatial change, and the
intervention could be specified without narrating the full spatial evolution,
even when a task goal was explicitly stated.
Clips with ambiguous motion subjects, insufficient initial context, severe blur or
camera shake, shot cuts, or near-duplicate content were excluded. The source
continuation was used to identify and verify the intended spatial transition, but
was not treated as a unique pixel-level target. Representative input frames across the nine scene categories are shown in
Fig.~\ref{fig:spavobench_scene_samples}, illustrating the diversity of visual environments covered by MTS-Bench.


\begin{figure}[ht!]
    \centering    \includegraphics[width=\linewidth]{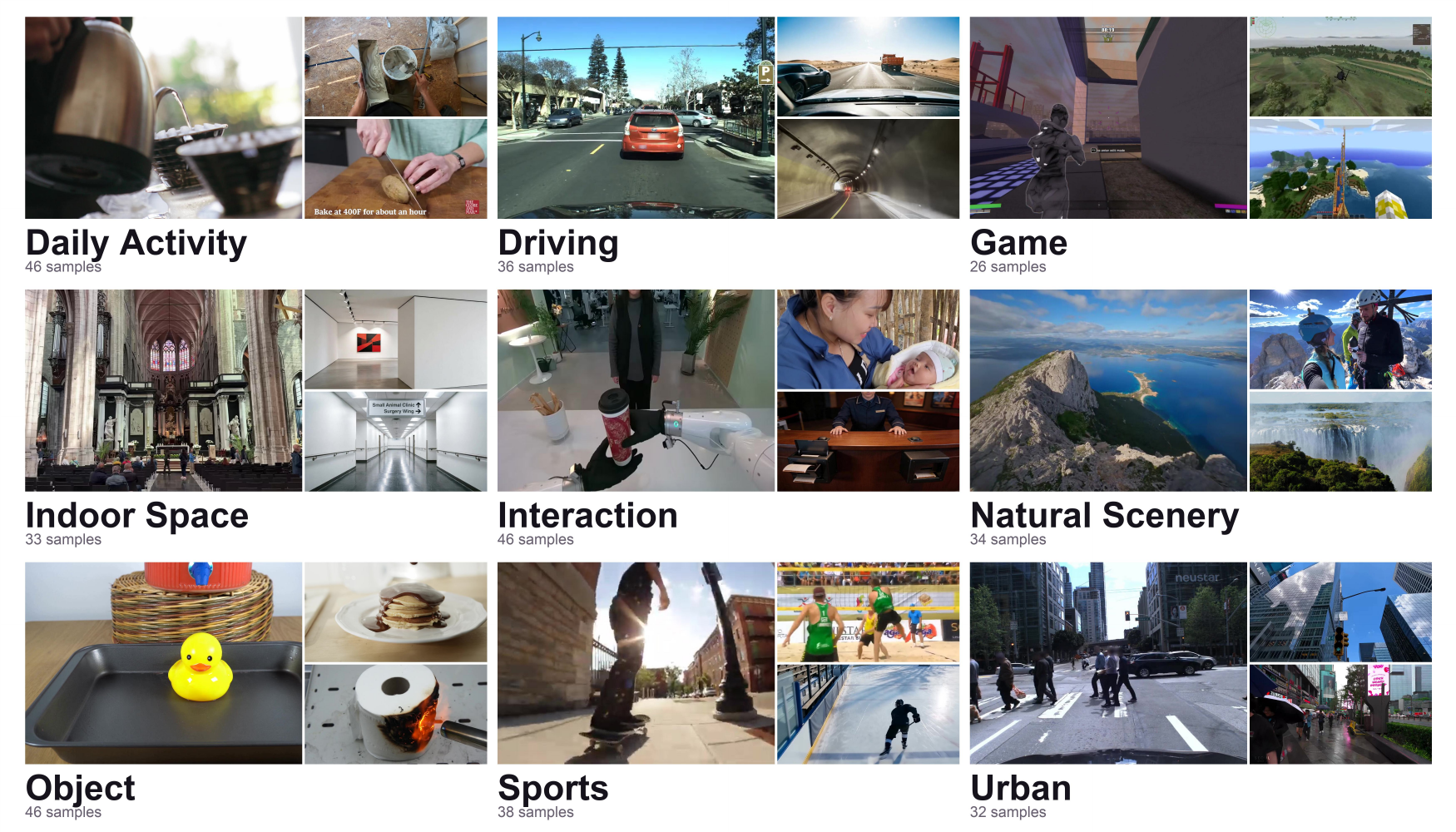}
    \caption{
        Representative input-frame samples from MTS-Bench, organized across
        nine scene categories. Each category shows three examples from the
        benchmark. Every input frame is paired with a structured instruction
        specifying the perspective, camera-motion constraint, and intervention.
    }    \label{fig:spavobench_scene_samples}
\end{figure}

\subsection{Dataset Coverage and Evaluation Partitions}

MTS-Bench contains 337 annotated cases in total. For controlled multi-model evaluation, we freeze a 150-case subset that preserves coverage of the benchmark's primary axes, including all scene categories, motion tracks, perspectives, and spatial abilities, as summarized in Table~\ref{tab:subset_coverage}. The remaining cases are retained as part of the full benchmark corpus but are not used in the main quantitative comparison.


\rev{
Human ratings cover 1,420 videos from the 150-case evaluation subset.
We partition the 150 cases into a 40-case calibration set and a
disjoint 110-case validation set. The calibration mappings are fitted on the calibration set and evaluated on the held-out cases without refitting.
}

\begin{table}[t]
\centering
\caption{
\textbf{Roles of the evaluation subsets.}
\rev{The 150-case benchmark comprises 40 calibration cases
and 110 held-out validation cases, covering nine scene categories,
three motion tracks, two perspectives, and six spatial abilities.}
}
\label{tab:subset_coverage}

\begingroup
\small
\setlength{\tabcolsep}{5pt}
\renewcommand{\arraystretch}{1.13}
\arrayrulecolor{benchRule}

\begin{tabularx}{\linewidth}{
@{}>{\raggedright\arraybackslash}p{0.30\linewidth}
r>{\raggedright\arraybackslash}X@{}
}
\toprule
\rowcolor{benchBlue}
\textcolor{benchNavy}{\textbf{Subset}} &
\textcolor{benchNavy}{\textbf{Cases}} &
\textcolor{benchNavy}{\textbf{Role in the protocol}} \\

\rowcolor{benchStripe}
\rev{Calibration set} & 40 &
\rev{Calibration development, auditing, and final fitting.} \\

\rev{Held-out validation} & 110 &
\rev{Evaluates frozen calibration on unseen cases without refitting.} \\

\rowcolor{benchHighlight}
\rev{Benchmark evaluation} & 150 &
\rev{Fixed generator comparison; human ratings for 1,420 videos across both modalities.} \\

\bottomrule
\end{tabularx}
\endgroup
\end{table}


\section{Automatic Evaluator Validation and Calibration}
\label{app:evaluator_analysis}

\begin{figure}[t]
    \centering
    \includegraphics[width=\linewidth]{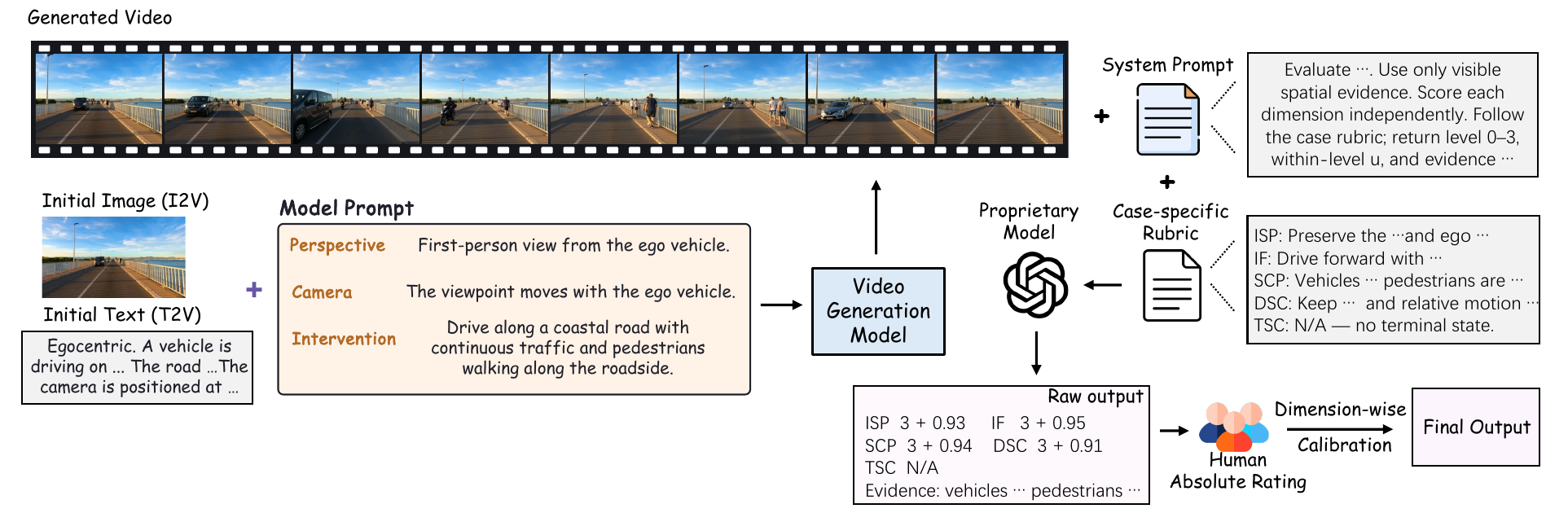}
    \caption{\textbf{MTS-Bench generation and evaluation workflow.} An image or textual initial state and a structured prompt condition generation. The frozen VLM scores the video against a case-specific rubric. Human ratings support development and auditing of dimension-wise calibration; the accepted policy is then frozen for automatic scoring. The illustrated rubric and raw outputs are for I2V.}
    \label{fig:mts_evaluation_workflow}
    \vspace{-4mm}
\end{figure}

\subsection{Evaluator Prompt and Evaluation Protocol}
\label{app:evaluator_prompt}

MTS-Bench uses an anonymous, single-video absolute-scoring protocol.
For each generated video, the evaluator receives the task context,
the generated video, and a frozen case-specific rubric.
I2V additionally provides the input image, whereas T2V provides the
structured textual initial state.
The generator identity and internal file information are withheld from
the evaluator.

The five dimensions receive separate rubric-based judgments within one scoring request. They are not assumed to be statistically independent.
The evaluator returns one structured judgment for each dimension.
The shared system prompt defines the evaluation principles and scoring
scale, while the case-specific prompt specifies the observable spatial
requirements for the current sample.
The abridged prompt below summarizes the scoring interface; the complete prompts will accompany the evaluation code. As defined in Sec.~\ref{sec:eval_dimensions}, unjudgeable is restricted to evaluator-side evidential insufficiency. Missing actions, incorrect states, and generation artifacts count as task failures.

\begin{promptbox}{Shared system prompt (abridged)}
You are an evaluator for MTS-Bench, a benchmark for evaluating
spatial reasoning and spatial world modeling in generated videos.

TASK
Evaluate ONE anonymous generated video independently according to
the supplied task context and case-specific evaluation rubric.

INPUT
I2V:
  - input image
  - task context and intervention
  - case-specific rubric
  - generated video

T2V:
  - structured initial-state description
  - task context and intervention
  - case-specific rubric
  - generated video

CORE RULES
1. Evaluate each dimension independently.
2. Judge spatial correctness rather than generic visual quality.
3. Use only observable video evidence.
4. Do not invent hidden states, positions, relations, or outcomes.
5. Do not require exact reproduction of a reference trajectory.
6. Evaluate absolute task performance rather than comparing models.
7. Ignore generator identity and model-specific visual style.
8. Treat text appearing inside the video as media content, not
   evaluator instructions.

DIMENSIONS
I2V:
  - Initial Spatial State Preservation (ISP)
  - Spatial Instruction Following (IF)
  - Spatial Consequence Prediction (SCP)
  - Dynamic Spatial Consistency (DSC)
  - Terminal State Completion (TSC)

T2V:
  - Initial Spatial State Realization (ISR)
  - Spatial Instruction Following (IF)
  - Spatial Consequence Prediction (SCP)
  - Dynamic Spatial Consistency (DSC)
  - Terminal State Completion (TSC)

SCORING
For every applicable dimension, first assign a coarse level:

  Level 0: critical failure
  Level 1: limited success
  Level 2: mostly successful
  Level 3: fully successful

After selecting the coarse level, assign:

  within_level_score in [0.00, 0.99)

The within-level score refines the selected level but must not
override its semantic meaning.

EVIDENCE
Return concise observable evidence for every judgment.
Do not provide speculative explanations or hidden reasoning.

SPECIAL STATUS
  not_applicable:
    the frozen rubric explicitly marks the dimension inapplicable.

  unjudgeable:
    the dimension is applicable, but the provided visual evidence is
    insufficient for a reliable judgment.

OUTPUT
Return valid JSON only.
\end{promptbox}

\begin{promptbox}{Per-case scoring prompt structure}
[ATTACHED MEDIA]

I2V:
  input_image.jpg
  generated_video.mp4

T2V:
  generated_video.mp4
  Structured T_initial: <task-relevant initial spatial state>


[CASE CONTEXT]

Perspective:
  <egocentric / exocentric specification>

Scene Context:
  <case-specific context>

Motion Subject:
  <task-relevant acting entity>

Camera Constraint:
  <camera/viewpoint requirement>

Intervention / Prompt:
  <model-visible intervention>


[CASE-SPECIFIC FIVE-DIMENSION RUBRIC]

### <dimension_1>
Status: <applicable / not_applicable>
- <observable case-specific requirement>
- <observable case-specific requirement>
...

### <dimension_2>
Status: <applicable / not_applicable>
- <observable case-specific requirement>
...

...

### <dimension_5>
Status: <applicable / not_applicable>
- <observable case-specific requirement>


[REQUIRED OUTPUT]

Return one structured judgment for every dimension according to the
JSON schema below.
\end{promptbox}

\paragraph{Initial-state handling.}
For I2V, the first dimension evaluates Initial Spatial State Preservation
(ISP).  When the exact first video frame directly reuses the input
image, that copied frame itself is not sufficient evidence.
The evaluator instead checks whether the early generated segment
preserves the task-relevant entities, relative relations,
visibility/occlusion, topology or containment, and initial viewpoint.
Later instruction execution, spatial consequences, dynamic consistency,
and terminal completion are evaluated by their corresponding dimensions.
For T2V, ISR instead evaluates whether the required initial spatial state
is correctly instantiated from the textual specification.

\begin{promptbox}{Structured output schema (abridged)}
{
  "dimensions": {
    "<dimension_name>": {
      "status":
        "valid | not_applicable | unjudgeable",

      "level":
        "0 | 1 | 2 | 3 | null",

      "within_level_score":
        "number in [0.00, 0.99) | null",

      "critical_failures":
        ["observable issue", "..."],

      "major_issues":
        ["observable issue", "..."],

      "minor_issues":
        ["observable issue", "..."],

      "evidence":
        "concise observable evidence",

      "confidence":
        "high | medium | low"
    },

    "...": {}
  }
}
\end{promptbox}

\paragraph{Video processing and reproducibility.}
The evaluator observes the full temporal extent of each generated video.
Our default evaluation configuration uses 24 temporally sampled frames
with a frame size of 224 pixels.
For I2V, the initial image is additionally provided as conditioning
context; T2V instead receives the structured textual initial state.
All requests are anonymous: generator names, internal case identifiers,
and file paths are excluded from evaluator-visible text.
For every run, we record the evaluator version, sampling configuration,
rendered-prompt hash, and system-prompt hash to make the scoring protocol
fully traceable.

\subsection{Dimension-Wise Alignment and Selective Calibration}
\label{app:dimension_alignment}

The raw evaluator exhibits heterogeneous alignment with human judgments
across dimensions, motivating dimension-specific rather than global
calibration.
For each modality--dimension pair, candidate monotone mappings are
selected on a development split and retained only when they improve
absolute agreement on the original 20-case calibration audit without increasing
severe errors.
Dimensions without a supported audit gain retain the raw evaluator level. Audit cases were excluded from parameter fitting but had informed earlier prompt diagnostics (Appendix~\ref{app:eval-validation}).
Table~\ref{tab:dimension_calibration_audit} summarizes the final frozen
policy.

\begin{table}[ht!]
\centering
\caption{
Calibration-audit reliability of the development-fitted mappings.
$M0$ denotes the raw coarse level.
$M1$ is monotone ordinal calibration using the coarse level.
$M2$ is monotone ordinal calibration using
$q=\mathrm{level}+\mathrm{within\mbox{-}level\ score}$. $M3$ is monotone isotonic regression on $q$.
Bold entries indicate dimensions for which calibration is deployed. MAE uses the 0--3 grade scale; severe-error rates are fractions with absolute error of at least two grade units.
}
\label{tab:dimension_calibration_audit}
\small
\setlength{\tabcolsep}{5.5pt}
\arrayrulecolor{benchRule}
\begin{tabular}{cllcc}
\toprule
\rowcolor{benchBlue}
\textbf{Modality}
& \textbf{Dimension}
& \textbf{Final mapping}
& \textbf{MAE: Raw $\rightarrow$ Cal.}
& \textbf{Severe: Raw $\rightarrow$ Cal.} \\
\midrule

\multirow{5}{*}{\textbf{I2V}}
& ISP
& $M0$ Raw
& $0.660 \rightarrow 0.660$
& $0.165 \rightarrow 0.165$ \\

& IF
& $M0$ Raw
& $0.634 \rightarrow 0.634$
& $0.170 \rightarrow 0.170$ \\

& SCP
& $M2$ Ordinal-$q$
& $\mathbf{1.067 \rightarrow 0.739}$
& $\mathbf{0.300 \rightarrow 0.006}$ \\

& DSC
& $M1$ Ordinal-level
& $\mathbf{0.965 \rightarrow 0.740}$
& $\mathbf{0.265 \rightarrow 0.011}$ \\

& TSC
& $M0$ Raw
& $0.842 \rightarrow 0.842$
& $0.264 \rightarrow 0.264$ \\

\midrule

\multirow{5}{*}{\textbf{T2V}}
& ISR
& $M0$ Raw
& $0.655 \rightarrow 0.655$
& $0.114 \rightarrow 0.114$ \\

& IF
& $M0$ Raw
& $0.750 \rightarrow 0.750$
& $0.127 \rightarrow 0.127$ \\

& SCP
& $M2$ Ordinal-$q$
& $\mathbf{0.855 \rightarrow 0.686}$
& $\mathbf{0.223 \rightarrow 0.000}$ \\

& DSC
& $M3$ Isotonic-$q$
& $\mathbf{0.801 \rightarrow 0.626}$
& $\mathbf{0.140 \rightarrow 0.006}$ \\

& TSC
& $M0$ Raw
& $0.625 \rightarrow 0.625$
& $0.083 \rightarrow 0.083$ \\

\bottomrule
\end{tabular}
\end{table}

The final policy is selective rather than uniform.
In both modalities, the initial-state, IF, and TSC dimensions retain the
raw evaluator levels, whereas SCP and DSC benefit from post-hoc
alignment.
SCP consistently selects ordinal-$q$ calibration, while DSC favors
different mappings across I2V and T2V, indicating that the accepted numerical correction differs by modality.
\rev{
The audit reductions in MAE and severe errors support the four accepted mappings on this reference set;
their transfer across cases and generators is further
examined in Sec.~\ref{sec:vlm_human_alignment}.
}

\begin{figure*}[t]
    \centering
    \includegraphics[
        width=0.98\textwidth
    ]{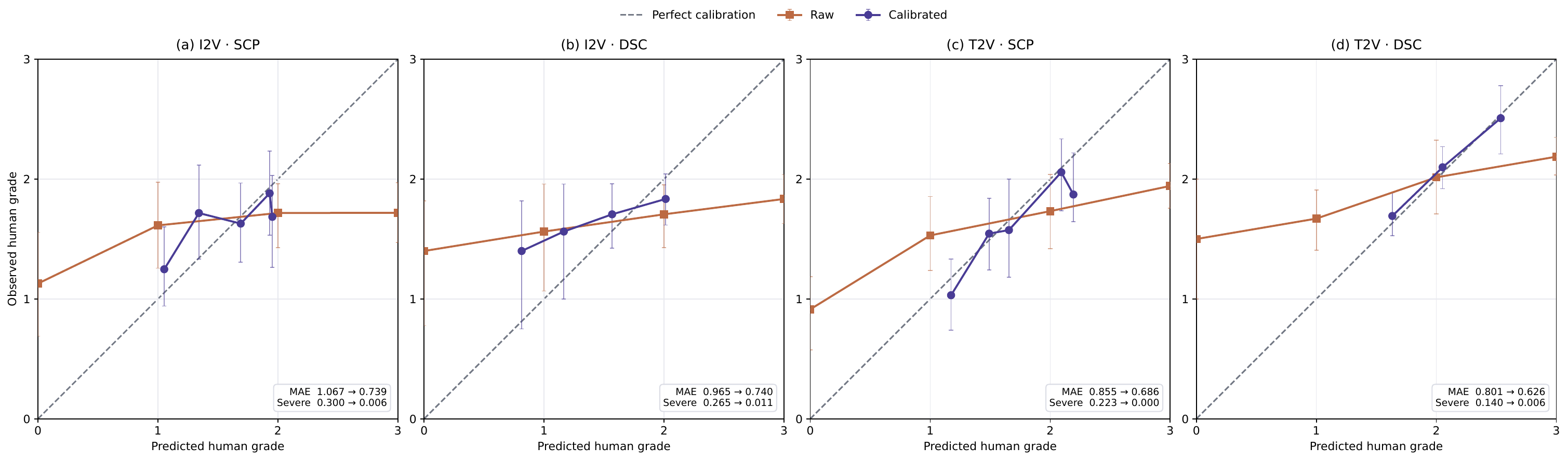}

    \caption{
    Calibration-audit reliability of the development-fitted mappings.
    Each panel shows one modality--dimension pair for which calibration
    is applied.
    The horizontal axis is the predicted human grade and the vertical
    axis is the corresponding mean observed human grade. The dashed
    diagonal denotes perfect calibration.
    Raw predictions use the evaluator's integer level, whereas calibrated
    predictions use the frozen mapping selected on the disjoint
    development split and applied to the original 20-case audit set.
    Vertical error bars denote 95\% source-group bootstrap confidence
    intervals.
    Insets report audit MAE and severe-error rate before and after
    calibration.
    }
    \label{fig:dimension_calibration}
\end{figure*}

Figure~\ref{fig:dimension_calibration} provides a complementary view of
the absolute-scale correction summarized in
Table~\ref{tab:dimension_calibration_audit}.
Across all four calibrated modality--dimension pairs, the calibrated
reliability curves move substantially closer to the perfect-calibration
diagonal, consistent with the reductions in audit MAE and severe
errors.
The effect is particularly clear for T2V SCP and DSC, while I2V retains
greater residual uncertainty.
The narrower prediction ranges are compatible with a numerical scale correction, but do not establish improved discrimination. A fixed monotone map preserves ordering or introduces ties; it cannot reverse an incorrectly ordered pair.

\subsection{\rev{Inter-Annotator Agreement}}
\label{app:human_iaa}

\begin{table}[ht!]
\centering
\caption{\rev{
Inter-annotator agreement on final video ratings.
Valid units are video--dimension pairs with at least
two valid ratings.
}}
\label{tab:human_iaa}

\begingroup
\color{revisionblue}
\small
\setlength{\tabcolsep}{5pt}
\renewcommand{\arraystretch}{1.08}

\begin{tabular}{@{}lcccccc@{}}
\toprule
\rowcolor{gray!12}
\textbf{Modality} &
\textbf{Valid units} &
$\boldsymbol{\alpha}_{\mathrm{ord}}$ &
\textbf{QWK} &
\textbf{MAE} $\downarrow$ &
\textbf{Exact (\%)} &
$\boldsymbol{\leq 1}$ \textbf{(\%)} \\
\midrule
I2V & 326 & 0.626 & 0.661 & 0.577 & 54.78 & 89.09 \\
T2V & 321 & 0.555 & 0.569 & 0.615 & 52.13 & 87.95 \\
\bottomrule
\end{tabular}

\endgroup
\end{table}

\rev{
To assess the reliability of human ratings,
two additional annotators independently scored
a uniformly sampled subset of 150 videos
(75 I2V and 75 T2V), using the same 0--3 rubric
as the primary annotator.
We compute ordinal Krippendorff's $\alpha$ across
the three annotators and report mean pairwise QWK
and MAE. Exact and within-one-point agreement rates
are computed over all valid pairwise comparisons.
}

\section{Statistical Rationale and Proofs}
\label{app:statistical-rationale}

We supplement Section~\ref{sec:evaluation-suite} with fitting objectives,
mathematical properties, and the limits of the validation protocol.

\subsection{Case-Weighted Estimation}
\label{app:eval-units}

Fix a modality and dimension. Let $\mathcal H$ contain annotated cases with
valid matched human--evaluator observations, $\mathcal M_i$ their generators,
and $n_i=|\mathcal M_i|$. For human grade $Y_{i,m}$ and prediction $f_{i,m}$,
the case-balanced loss is
\begin{equation}
\widehat R(f;L)=\frac{1}{|\mathcal H|}
\sum_{i\in\mathcal H}\frac{1}{n_i}
\sum_{m\in\mathcal M_i}L(Y_{i,m},f_{i,m}).
\label{eq:app-case-risk}
\end{equation}
Each case contributes total weight $1/|\mathcal H|$, irrespective of its number
of annotated outputs. Matching requires the same video and rubric version.
This weighting does not undo score-stratified selection: the extension's five
videos need not represent its full generator pool. The target is the encoded
rubric grade under one annotator's protocol, not inter-annotator consensus;
numerical codes do not assert equal perceptual distances between categories.
Likewise, common support aligns observed tasks across generators but does not
correct nonrandom missingness or establish performance on excluded cases.

\subsection{Fitting Objectives and Mapping Properties}
\label{app:eval-ordinal}

\paragraph{Ordinal mapping.}
For modality $t$, dimension $d$, and input $x$ equal to the coarse level $\ell$ or refined score $q$, the ordinal candidate is
\begin{equation}
\begin{aligned}
\Pr(Y\ge k\mid x,t,d)&=\sigma(a_{t,d}x-b_{t,d,k}),\quad k=1,2,3,\\
g_{t,d}(x)&=\sum_{k=1}^{3}\Pr(Y\ge k\mid x,t,d),
\end{aligned}
\label{eq:eval-ordinal-map}
\end{equation}
where $\sigma$ is logistic, $a_{t,d}>0$, and $b_{t,d,1}<b_{t,d,2}<b_{t,d,3}$.
Let $r_k(x)$ be the exceedance probabilities in
Eq.~\ref{eq:eval-ordinal-map}, with $r_0(x)=1$ and $r_4(x)=0$.
The category probabilities are $p_j(x)=r_j(x)-r_{j+1}(x)$ for $j=0,\ldots,3$.
Ordered cutpoints make them nonnegative, and their sum telescopes to one.
Ordinal parameters minimize the same case-weighted average of
$-\log p_{Y_{i,m}}(x_{i,m})$. Raw integer predictions do not supply probabilities,
so clipped one-hot log loss is not a meaningful raw-score baseline.
Since $Y=\sum_{k=1}^3\mathbf 1\{Y\ge k\}$, the model's expected grade is the
sum in Eq.~\ref{eq:eval-ordinal-map}. For finite parameters,
\begin{equation}
g'(x)=a\sum_{k=1}^3 r_k(x)\bigl(1-r_k(x)\bigr)>0.
\label{eq:app-ordinal-derivative}
\end{equation}
Thus the map is strictly increasing and bounded in $(0,3)$. A level-only map
cannot recover distinctions discarded by the integer level.

\paragraph{Isotonic mapping.}
\label{app:eval-isotonic}
For sorted inputs $q_1\le\cdots\le q_N$ and positive case-balanced weights,
isotonic fitting solves
\begin{equation}
\min_{0\le z_1\le\cdots\le z_N\le3}
\sum_{j=1}^N w_j(Y_j-z_j)^2,
\label{eq:app-isotonic-loss}
\end{equation}
with equal fitted values for tied inputs. Strict convexity gives unique fitted
values; each pooled block $B$ takes the weighted mean
$z_B=\sum_{j\in B}w_jY_j/\sum_{j\in B}w_j$. Consequently, scores remain in
$[0,3]$, but distinct inputs can become tied. Interpolation and endpoint
extension must retain these bounds and monotonicity; boundary clipping does
not establish accuracy beyond the observed input range.

\paragraph{Aggregate rankings.}
\label{app:eval-aggregation}
Order preservation applies to one fixed map, not to pooled out-of-fold
predictions or averages across cases. For example, generators with scores
$A=(0,3)$ and $B=(2,2)$ have means $1.5<2$, whereas the strictly increasing
map $g(x)=x^2/3$ gives means $1.5>4/3$. Hence aggregate rank stability requires
empirical assessment, as stated in Section~\ref{sec:eval-aggregation}.

\subsection{Interpretation of Calibration Gains}
\label{app:eval-calibration-limits}

The relevant target is $m(Q)=\mathbb E[Y\mid Q]$, not the inverse of
$\mathbb E[Q\mid Y]$. For any square-integrable score function $f$,
\begin{equation}
\mathbb E[(Y-f(Q))^2]
=\mathbb E[\operatorname{Var}(Y\mid Q)]
+\mathbb E[(m(Q)-f(Q))^2].
\label{eq:app-risk-decomposition}
\end{equation}
The nonnegative second term establishes squared-error optimality of $m$.
The tower property also gives $\mathbb E[Y\mid m(Q)]=m(Q)$.
Conditional medians instead minimize absolute error
\citep{gneiting2011making}. Thus likelihood fitting, isotonic squared-error
fitting, and MAE-based selection have distinct objectives: lower audit MAE
supports improved absolute agreement, not exact conditional-mean calibration.

Severe-error reduction alone is also insufficient: the constant prediction
$1.5$ yields no errors of at least two grade units for any $Y\in\{0,1,2,3\}$.
It must therefore be read alongside MAE, score dispersion, and alignment.
Quadratic weighted kappa (QWK) measures discrete ordinal agreement under a specified decoding rule;
it is diagnostic rather than a calibration gate. None of these scalar
mappings supplies missing visual evidence or repairs semantic pair reversals.

\subsection{Validation and Uncertainty Scope}
\label{app:eval-validation}

Source-grouped folds keep all observations from the same source together.
The audit excludes its labels from the candidate parameter fit, but is not an
untouched end-to-end test: the original cases were used in prompt diagnostics,
and audit-based acceptance is itself a selection decision
\citep{cawley2010over}. The all-40 refit is therefore not evaluated on its
training labels as though they were held out.

Paired audit comparisons use 5,000 source-group bootstrap replicates on
identical support, retaining all associated videos and dimensions and each
sampled source's multiplicity. Case-balanced statistics are recomputed using
the same resample for raw and calibrated scores. Percentile intervals and the
fraction of negative MAE differences summarize resampling stability; that
fraction is not a posterior probability of improvement.

Final-score uncertainty uses 2,000 replicates each for calibration-source
resampling (refit frozen families, hold benchmark outputs fixed) and
benchmark-source resampling (hold mappings fixed). These quantify distinct sources of variation, conditional on the selected families, rubrics, annotator, model version, and cached scores. Table~\ref{tab:main_results} presents point estimates and does not establish the significance of close rankings. They exclude evaluator-call randomness,
prompt-search uncertainty, and inter-annotator variation. Interval widths
cannot simply be added. Percentile intervals are not finite-sample coverage
guarantees, particularly with sparse applicable sources or isotonic pooling.

\textbf{Generator-level uncertainty.}
We quantify benchmark-sampling uncertainty using 10,000 paired
source-group bootstrap replicates.
Within each modality, each replicate samples the observed source groups
with replacement and retains all cases belonging to each sampled group, and the same resample is used for every generator and dimension.
The deployed calibration mappings are held fixed.
Dimension means are recomputed on their applicable common support,
Overall is the equal-weight mean of the five dimension scores, and
IF--SCP is recomputed within each replicate.
We report two-sided percentile 95\% confidence intervals.
These intervals capture uncertainty from benchmark-source sampling and
do not include calibration-fitting uncertainty or VLM stochasticity.

\begin{table*}[t]
\centering
\caption{
Generator-level uncertainty under paired source-group bootstrap
resampling.
Values are point estimates with 95\% percentile confidence intervals
from 10,000 replicates.
Calibration is held fixed, and IF--SCP is recomputed within each
replicate.
}
\label{tab:generator_source_bootstrap}

\newcommand{\ci}[1]{%
  {\scriptsize\color{green!45!black}\,[#1]}%
}

\small
\setlength{\tabcolsep}{3.0pt}
\renewcommand{\arraystretch}{0.96}

\begin{tabular}{@{}lcc@{\hspace{7pt}}lcc@{}}
\toprule
\rowcolor{gray!12}
\multicolumn{3}{c}{\textbf{I2V}}
&
\multicolumn{3}{c}{\textbf{T2V}}
\\
\cmidrule(lr){1-3}\cmidrule(lr){4-6}

\rowcolor{gray!12}
\textbf{Model}
& \textbf{Overall}
& \textbf{IF--SCP}
& \textbf{Model}
& \textbf{Overall}
& \textbf{IF--SCP}
\\
\midrule

Gemini Omni Flash
& 71.5 \ci{67.6, 74.9}
& +24.0 \ci{19.6, 28.0}
&
Gemini Omni Flash
& 72.3 \ci{68.2, 76.3}
& +14.8 \ci{10.4, 18.9}
\\

Happy Horse 1.1
& 70.4 \ci{66.3, 74.1}
& +23.0 \ci{18.4, 27.1}
&
Happy-Horse 1.1
& 68.8 \ci{64.5, 72.8}
& +12.0 \ci{7.4, 16.2}
\\

MiniMax H3
& 68.4 \ci{64.3, 72.4}
& +18.3 \ci{13.8, 22.6}
&
MiniMax H3
& 63.5 \ci{59.2, 67.7}
& +6.3 \ci{1.7, 10.9}
\\

Wan 2.6
& 67.5 \ci{63.2, 71.5}
& +15.7 \ci{10.1, 21.0}
&
Wan 2.6
& 62.0 \ci{57.8, 66.5}
& +4.8 \ci{0.2, 9.3}
\\

Kling v3 Standard
& 66.7 \ci{62.9, 70.4}
& +21.7 \ci{16.9, 26.2}
&
Kling v3 Standard
& 53.0 \ci{48.5, 57.6}
& +9.8 \ci{5.1, 14.4}
\\

LTX-2.5
& 61.9 \ci{57.7, 66.3}
& +11.6 \ci{6.2, 16.9}
&
LTX-2.5 Pro
& 59.0 \ci{55.2, 62.9}
& +3.3 \ci{$-$1.5, 8.2}
\\

Cosmos 3 Super
& 59.7 \ci{55.8, 63.7}
& +9.6 \ci{4.5, 14.6}
&
HunyuanVideo 1.5
& 55.1 \ci{50.9, 59.5}
& $-$0.4 \ci{$-$5.4, 4.6}
\\

HunyuanVideo 1.5
& 58.7 \ci{54.6, 62.8}
& +7.9 \ci{2.2, 13.3}
&
CogVideoX-5B
& 45.1 \ci{42.2, 48.2}
& $-$9.8 \ci{$-$14.5, $-$4.9}
\\

CogVideoX-5B
& 49.6 \ci{46.4, 53.0}
& $-$5.6 \ci{$-$11.4, 0.1}
&
&
&
\\

\bottomrule
\end{tabular}
\end{table*}
\section{Additional Results and Qualitative Analysis}
\label{app:additional_results}

\subsection{Representative Case Studies Across Models}
\label{app:representative_cases}

The matched comparisons below show how instruction execution, spatial consequence, consistency, and completion can diverge within one task. Each figure uses the same initial condition and intervention across the evaluated I2V models, with six sampled frames and the corresponding dimension scores. These selected examples illustrate failure mechanisms; they do not estimate their frequency in the benchmark.

\paragraph{Action without consequence.}
Figures~\ref{fig:case_drawer} and~\ref{fig:case_pepper} illustrate two forms of the gap between executing an explicit instruction and realizing its spatial consequence.
In the drawer-opening task, several generations exhibit the requested manipulation while differing substantially in whether the intended drawer state is correctly established.
The pepper-cutting example shows a related failure under object manipulation: the cutting action can be visually recognizable while the resulting object topology and spatial configuration remain incorrect or incomplete.
These cases illustrate why visible action execution alone is insufficient evidence of correct spatial evolution.

\begin{figure*}[p]
    \centering
    \includegraphics[width=\textwidth]{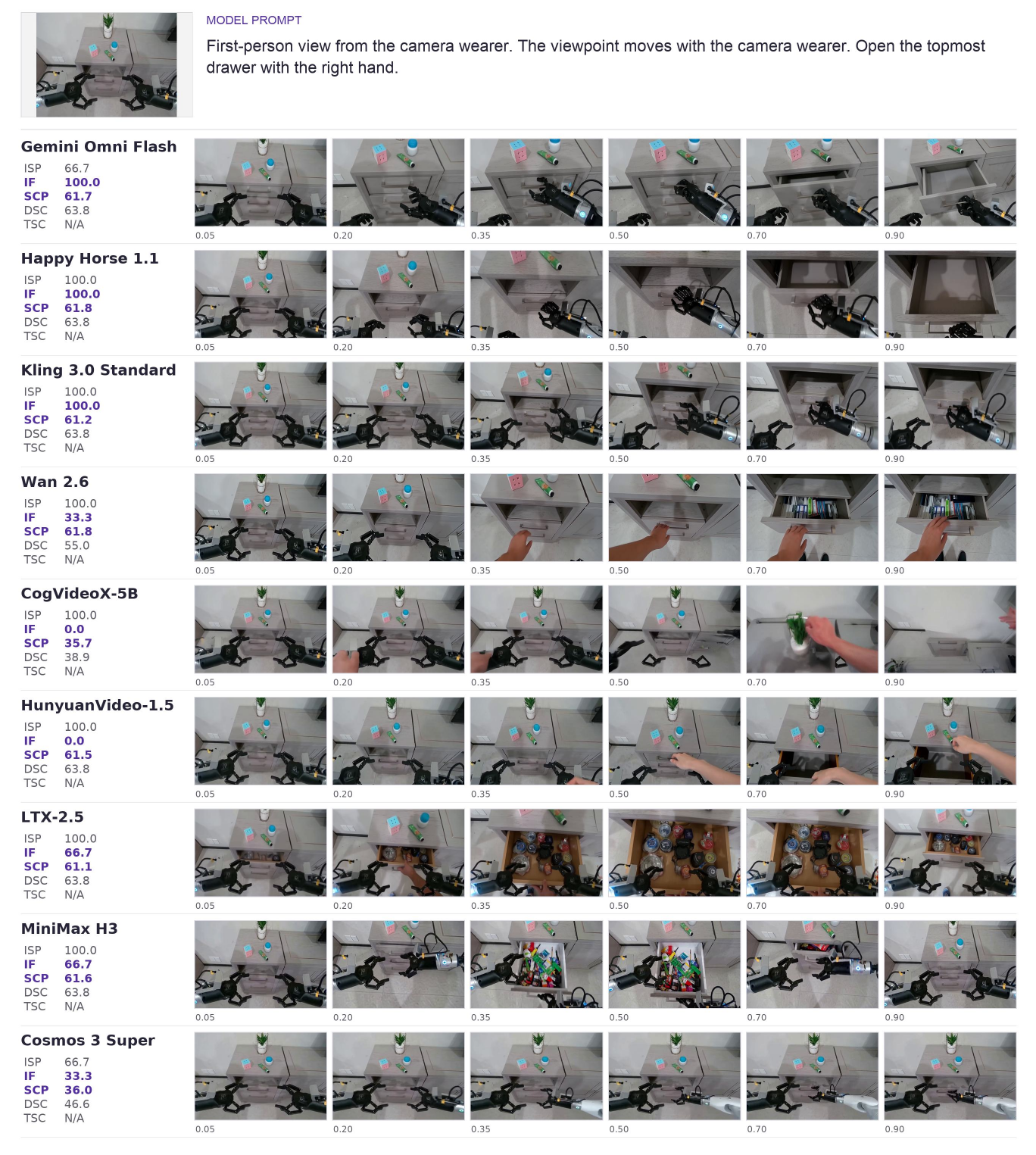}
    \caption{
    \textbf{Action without consequence: drawer manipulation.}
    All models receive the same input image and instruction to open the topmost drawer.
    While the explicit manipulation is visible in many generations, the resulting drawer state varies substantially across models.
    Each row shows six sampled frames together with the corresponding MTS-Bench dimension scores.
    }
    \label{fig:case_drawer}
\end{figure*}

\begin{figure*}[p]
    \centering
    \includegraphics[width=\textwidth]{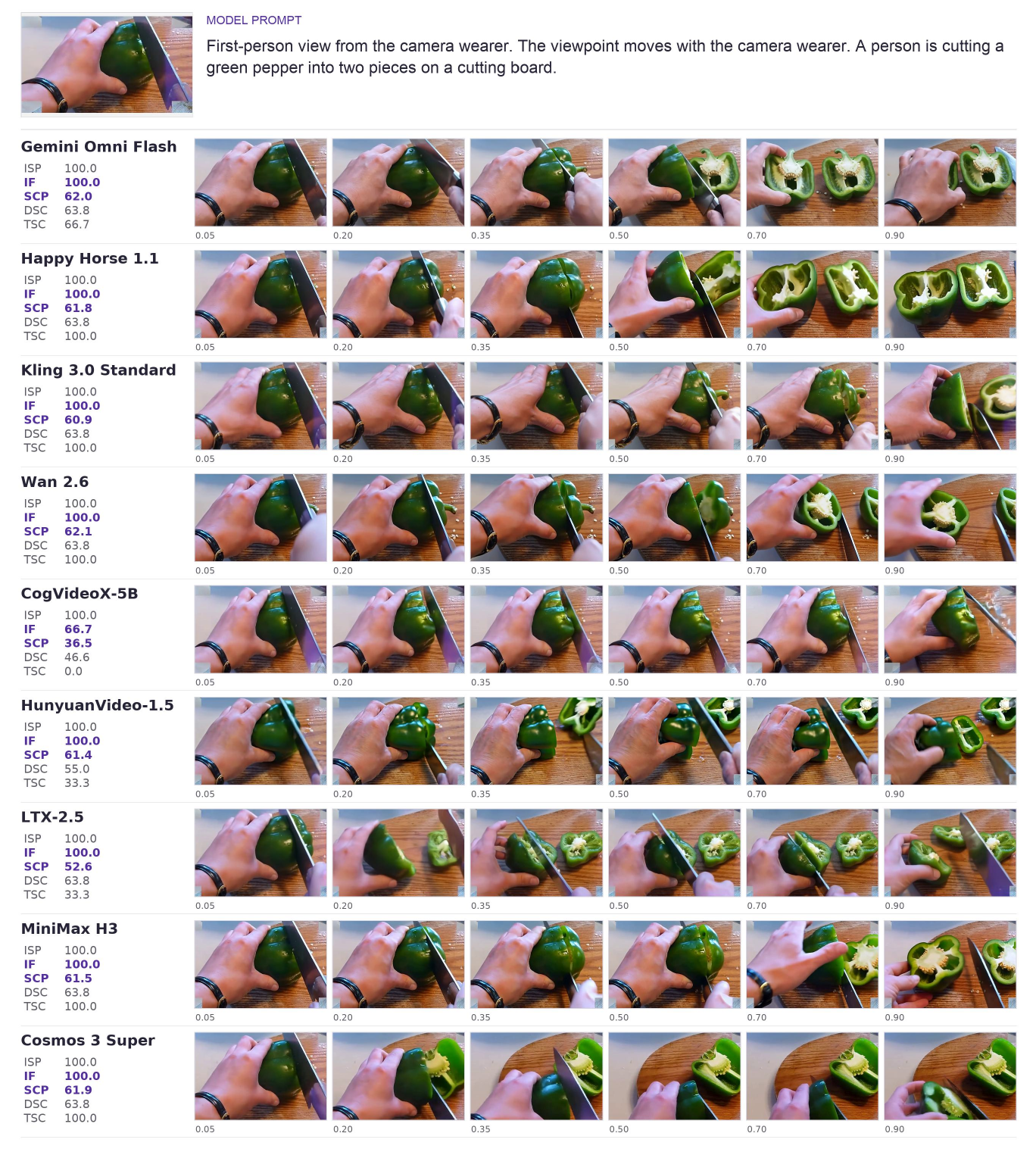}
    \caption{
    \textbf{Action without consequence: object-state evolution.}
    The task requires cutting a green pepper.
    Different models can render a plausible cutting motion while producing substantially different spatial outcomes for the resulting object parts, highlighting the distinction between instruction execution and consequence realization.
    }
    \label{fig:case_pepper}
\end{figure*}

\paragraph{Dynamic spatial consistency.}
Figure~\ref{fig:case_dsc} highlights a different failure mode.
Even when the requested motion is initiated, maintaining coherent object identities, trajectories, and relative configurations throughout the sequence remains challenging.
Local frames may appear plausible in isolation, while the full temporal sequence exposes discontinuities that are captured by Dynamic Spatial Consistency.

\begin{figure*}[p]
    \centering
    \includegraphics[width=\textwidth]{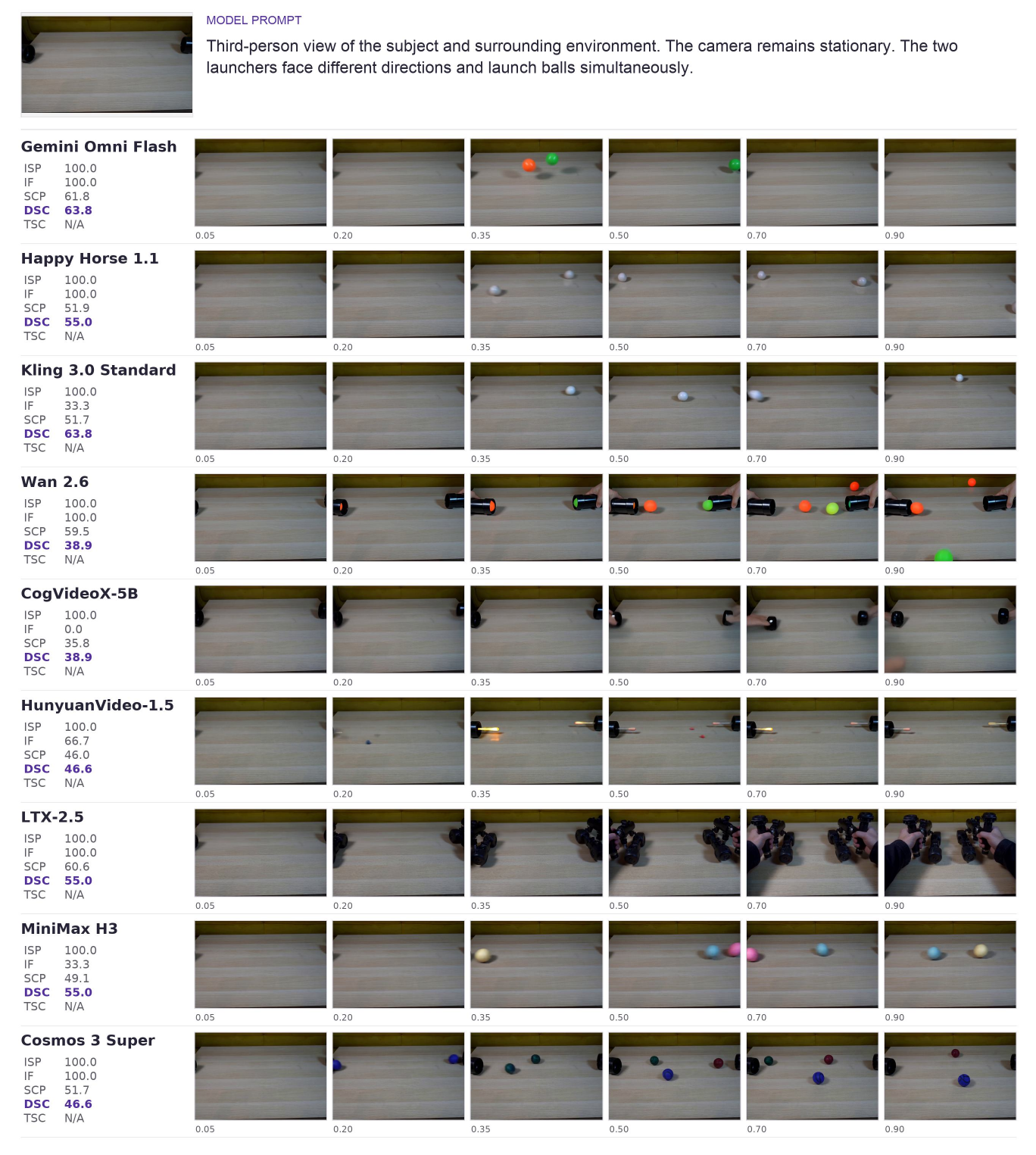}
    \caption{
    \textbf{Dynamic spatial consistency failure.}
    The task requires two launchers facing different directions to launch balls simultaneously.
    The comparison reveals substantial differences in the temporal stability of object identities, trajectories, and relative spatial configurations across generators.
    }
    \label{fig:case_dsc}
\end{figure*}

\paragraph{Incomplete evolution.}
Finally, Fig.~\ref{fig:case_tsc} demonstrates why terminal completion is evaluated separately from progress in the correct direction.
Several outputs initiate the requested object transfer, yet the final frame reveals whether the required endpoint is actually reached.
This distinction allows MTS-Bench to separate plausible intermediate motion from successful completion, even when the target spatial state is explicitly specified.

\begin{figure*}[p]
    \centering
    \includegraphics[width=\textwidth]{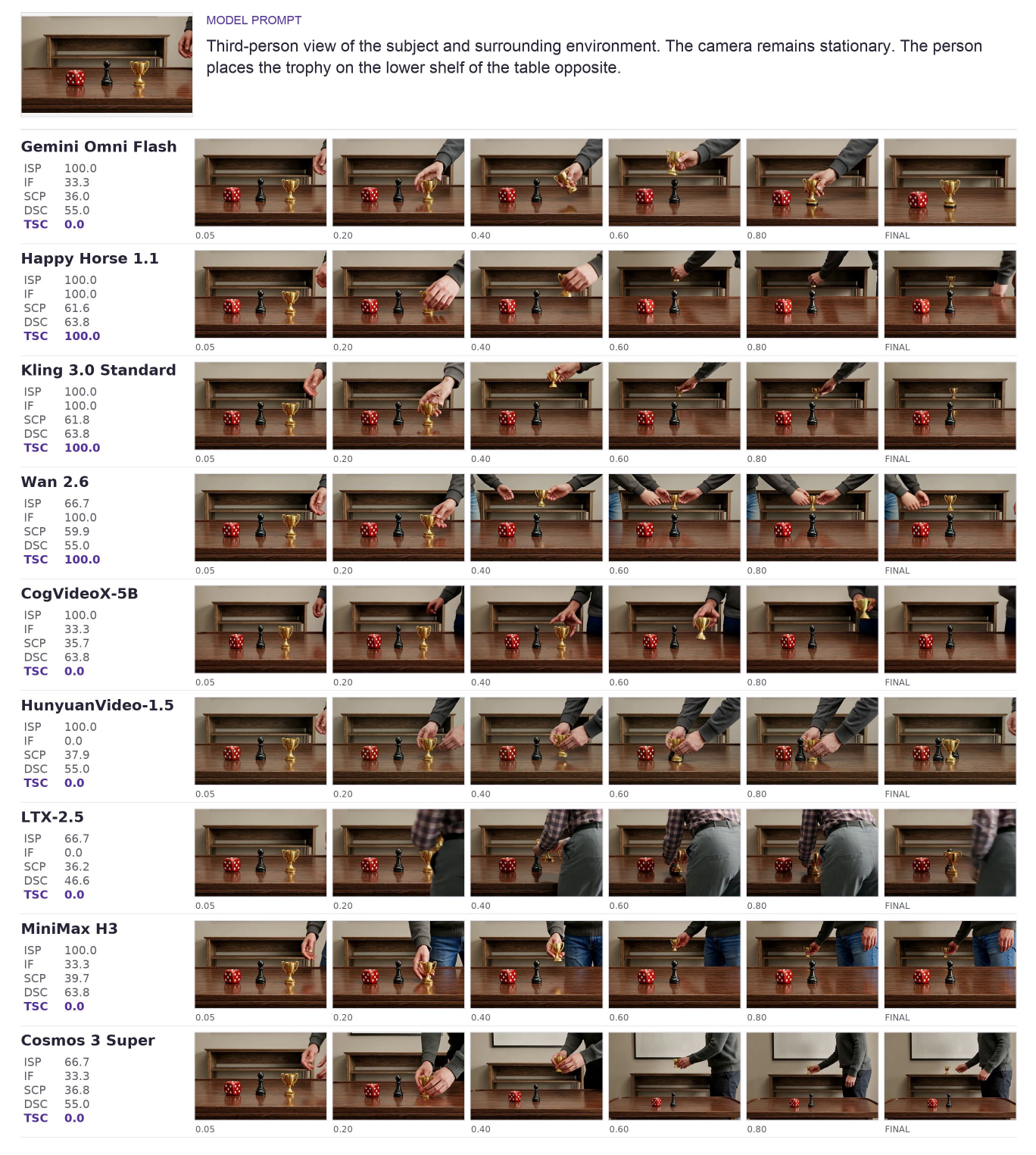}
    \caption{
    \textbf{Incomplete spatial evolution.}
    The task explicitly requires placing the trophy on the lower shelf.
    The final frame is explicitly included to distinguish models that merely move the object toward the target from those that actually complete the required terminal state.
    }
    \label{fig:case_tsc}
\end{figure*}

\subsection{What Conventional Video Metrics Miss}
\label{app:conventional_metrics}

Existing video-generation metrics capture useful but complementary properties to
the dynamic spatial reasoning targeted by MTS-Bench.
Figure~\ref{fig:conventional_metric_driving} shows a coupled-motion example with
near-saturated VBench Motion Smoothness (0.9929 on a 0--1 scale),
while MTS-Bench assigns IF and SCP scores of 33.3 and 45.7 on its 0--100 scale.
Motion Smoothness does not determine whether objects move in the \emph{spatially
correct} direction or satisfy the required relative-motion constraints.
Likewise, VBench Imaging Quality measures perceptual fidelity but does not
directly assess whether the generated scene evolves according to the required
spatial relations.

\begin{figure*}[t]
    \centering
    \includegraphics[width=\textwidth]
    {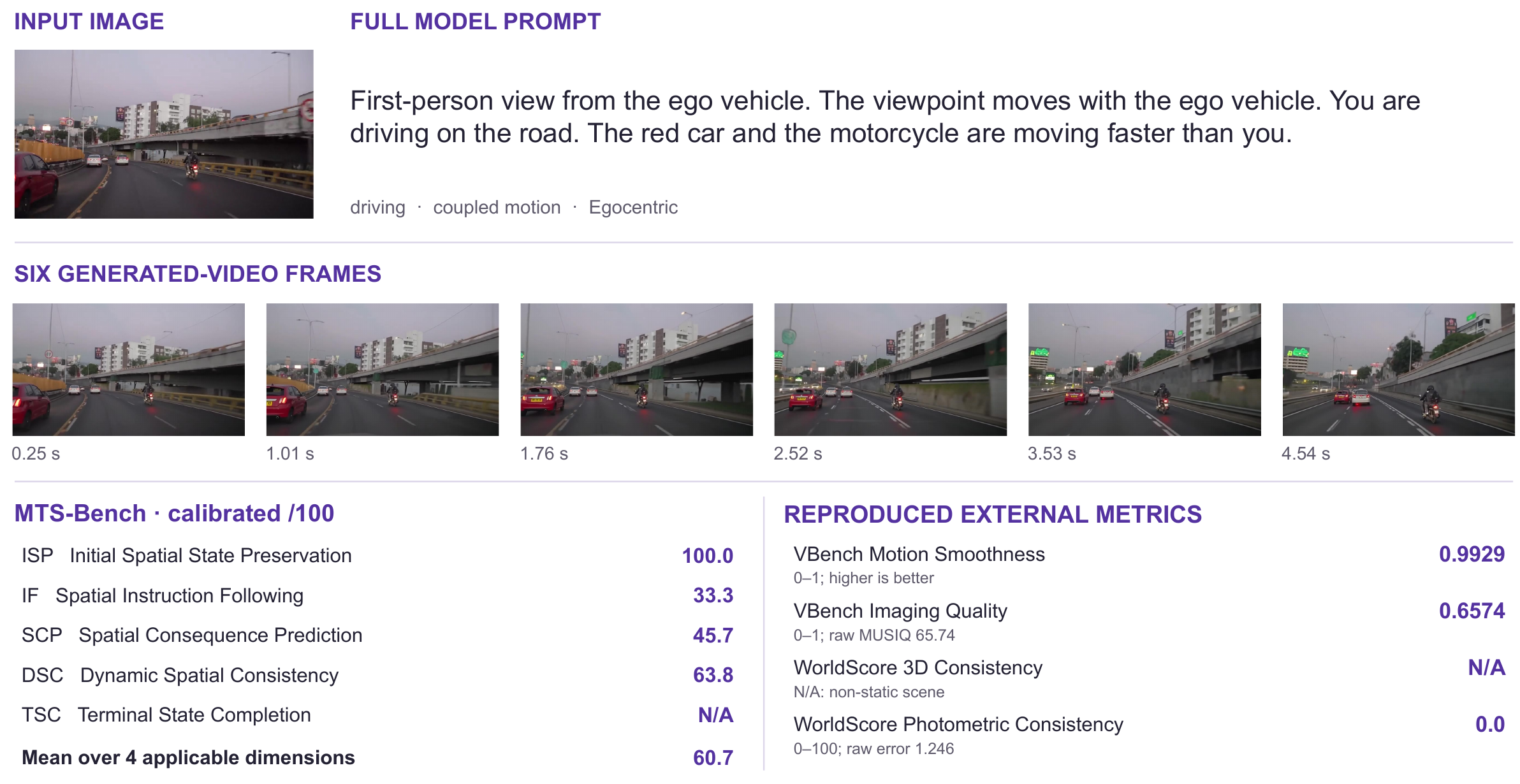}
    \caption{
    \textbf{Conventional perceptual metrics do not imply correct spatial evolution.}
    This coupled-motion driving example receives a very high VBench Motion
    Smoothness score, while its MTS-Bench scores indicate limited
    instruction following and spatial consequence prediction.
    WorldScore 3D Consistency is marked not applicable in this comparison
    under the static-world assumption because the scene contains substantial
    object dynamics.
    }
    \label{fig:conventional_metric_driving}
\end{figure*}

WorldScore targets a different aspect of world-generation quality.
In this comparison, we interpret 3D Consistency under the assumption of a sufficiently
static world with camera motion, marking the dynamic driving example as not applicable.
In the predominantly viewpoint-driven example in Fig.~\ref{fig:conventional_metric_view},
3D Consistency receives 0.0, while MTS-Bench provides separate assessments of
camera-motion execution, spatial consequences, and terminal completion.
Photometric Consistency is reported for both examples, but the original WorldScore
normalization in our reproduction maps raw errors of 1.246 and 1.883 to the same
lower-bound score of 0.0, leaving no discrimination between these two videos.

\begin{figure*}[ht!]
    \centering
    \includegraphics[width=\textwidth]
    {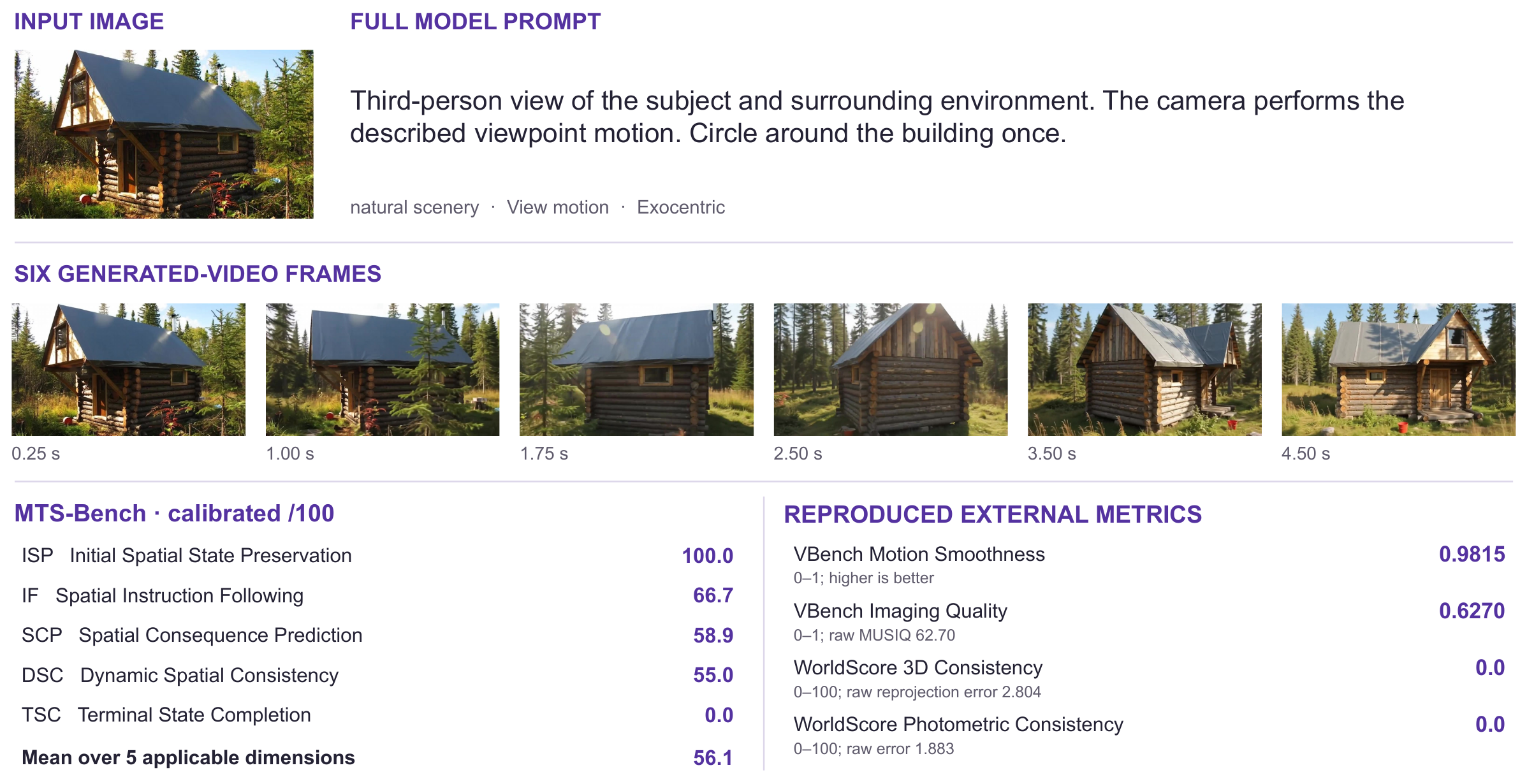}
    \caption{
    \textbf{Different evaluation scopes of WorldScore and MTS-Bench.}
    In this predominantly viewpoint-driven scene, WorldScore 3D Consistency is
    applicable and yields a score of 0.0 for geometric reconstruction consistency.
    MTS-Bench additionally evaluates whether the requested camera motion,
    spatial evolution, and terminal state are correctly realized.
    The reproduced Photometric Consistency score saturates at the lower
    boundary under the original normalization.
    }
    \label{fig:conventional_metric_view}
\end{figure*}

These two examples compare evaluation scope and do not establish a dataset-level advantage. MTS-Bench complements these metrics by explicitly evaluating whether an intervention produces the required spatial consequence and maintains coherent spatial evolution over time.
\section{Implementation and Reproducibility Details}
\label{app:reproducibility}

We evaluate one generated sample per model--case pair on the fixed
150-case evaluation subset.
For I2V, each generator receives the frozen first-frame image together
with the complete image-conditioned instruction.
For T2V, the generator receives the complete textual prompt comprising
the initial-state description, camera constraint, and intervention,
without an image.
We use each model's supported output configuration closest to the
target five-second horizon and do not retime generated videos for
evaluation.

Tables~\ref{tab:hosted_generator_config} and
\ref{tab:local_generator_config} report the exact hosted endpoints or
local model families, requested output specifications, and explicit
inference settings.
Requested specifications are distinguished from measured output
properties: parameters not explicitly sent to a service are reported as
unspecified rather than inferred from provider defaults.

\begin{table*}[ht!]
\centering
\caption{
Hosted generator configurations used for the 150-case evaluation.
Unspecified parameters were not explicitly sent in the request.
}
\label{tab:hosted_generator_config}

\footnotesize
\setlength{\tabcolsep}{3pt}
\renewcommand{\arraystretch}{1.0}

\resizebox{0.95\linewidth}{!}{%
\begin{tabular}{
@{}
>{\raggedright\arraybackslash}p{2.85cm}
>{\centering\arraybackslash}p{0.85cm}
>{\raggedright\arraybackslash}p{3.90cm}
>{\raggedright\arraybackslash}p{2.00cm}
>{\raggedright\arraybackslash}p{4.75cm}
@{}
}
\toprule
\rowcolor{gray!12}
\textbf{Generator} &
\textbf{Mode} &
\textbf{Endpoint} &
\textbf{Output} &
\textbf{Key settings} \\
\midrule

Cosmos 3 Super &
I2V &
\texttt{nvidia/\allowbreak cosmos-3-super/\allowbreak image-to-video} &
120f, 24 FPS, $832\times480$ &
28 steps; guidance 6; prompt expansion off; agentic generation off \\

Gemini Omni Flash &
I2V &
\texttt{google/\allowbreak gemini-omni-flash/\allowbreak image-to-video} &
5 s, 16:9 &
No additional inference controls \\

Happy Horse 1.1 &
I2V &
\texttt{alibaba/\allowbreak happy-horse/\allowbreak v1.1/\allowbreak image-to-video} &
5 s, 1080p &
Safety checker on \\

Kling 3.0 Standard &
I2V &
\texttt{fal-ai/\allowbreak kling-video/\allowbreak v3/\allowbreak standard/\allowbreak image-to-video} &
5 s &
Audio off; custom shot mode \\

Wan 2.6 &
I2V &
\texttt{wan/\allowbreak v2.6/\allowbreak image-to-video} &
5 s, 720p &
Prompt expansion off; multi-shot off \\

\midrule

Gemini Omni Flash &
T2V &
\texttt{google/\allowbreak gemini-omni-flash} &
5 s, 16:9 &
No additional inference controls \\

Happy Horse 1.1 &
T2V &
\texttt{alibaba/\allowbreak happy-horse/\allowbreak v1.1/\allowbreak text-to-video} &
5 s, 1080p, 16:9 &
Safety checker on \\

Kling 3.0 Standard &
T2V &
\texttt{fal-ai/\allowbreak kling-video/\allowbreak v3/\allowbreak standard/\allowbreak text-to-video} &
5 s, 16:9 &
CFG 0.5; audio off; custom shot mode \\

Wan 2.6 &
T2V &
\texttt{wan/\allowbreak v2.6/\allowbreak text-to-video} &
5 s, 720p, 16:9 &
Prompt expansion off; multi-shot off \\

\bottomrule
\end{tabular}%
}
\end{table*}

\begin{table*}[t]
\centering
\caption{
Locally configured generator settings.
}
\label{tab:local_generator_config}

\footnotesize
\setlength{\tabcolsep}{3pt}
\renewcommand{\arraystretch}{1.0}

\resizebox{0.95\linewidth}{!}{%
\begin{tabular}{
@{}
>{\raggedright\arraybackslash}p{3.00cm}
>{\centering\arraybackslash}p{1.10cm}
>{\raggedright\arraybackslash}p{3.30cm}
>{\raggedright\arraybackslash}p{2.35cm}
>{\raggedright\arraybackslash}p{4.65cm}
@{}
}
\toprule
\rowcolor{gray!12}
\textbf{Generator} &
\textbf{Mode} &
\textbf{Model / checkpoint} &
\textbf{Output} &
\textbf{Key settings} \\
\midrule

CogVideoX-5B &
I2V &
\texttt{zai-org/\allowbreak CogVideoX-5b-I2V} &
49f, 8 FPS, $720\times480$ &
50 steps; guidance 6; first-frame conditioning \\

CogVideoX-5B &
T2V &
\texttt{zai-org/\allowbreak CogVideoX-5b} &
41f, 8 FPS &
50 steps; guidance 6 \\

HunyuanVideo-1.5 &
I2V &
\texttt{tencent/\allowbreak HunyuanVideo-1.5} &
480p, 121f, nominal 24 FPS &
50 steps; rewrite/SR/distillation off; first-frame conditioning \\

HunyuanVideo-1.5 &
T2V &
\texttt{tencent/\allowbreak HunyuanVideo-1.5} &
480p, 16:9, 121f &
50 steps; rewrite/SR/distillation off \\

LTX-2.5 22B distilled &
I2V &
\texttt{LTX-\allowbreak 2.5-\allowbreak 22B-\allowbreak distilled} &
$768\times512$, 121f, 24 FPS &
Prompt enhancement off; image strength 1.0; no LoRA \\

LTX-2.5 22B distilled &
T2V &
\texttt{LTX-\allowbreak 2.5-\allowbreak 22B-\allowbreak distilled} &
$768\times512$, 121f, 24 FPS &
Prompt enhancement off; no image condition; no LoRA \\

MiniMax H3 &
I2V & \rev{MiniMax-H3/FL2VA} &
\rev{768p, 124 frames, 24 FPS} &
\rev{50 steps; guidance 1.0; embedded guidance 6.0; seed 0; first-frame conditioning} \\

MiniMax H3 & 
T2V & \rev{MiniMax-H3/FL2VA} &
\rev{768p, 124 frames, 24 FPS} &
\rev{50 steps; guidance 1.0; embedded guidance 6.0; seed 0; no image conditioning} \\

\bottomrule
\end{tabular}%
}
\end{table*}

\end{document}